\documentclass{article} 
\usepackage{iclr2027_conference,times}

\usepackage{amsmath,amsfonts,bm}

\def\eqref#1{equation~\ref{#1}}

\def\1{\bm{1}}

\DeclareMathAlphabet{\mathsfit}{\encodingdefault}{\sfdefault}{m}{sl}
\SetMathAlphabet{\mathsfit}{bold}{\encodingdefault}{\sfdefault}{bx}{n}

\usepackage{hyperref}
\usepackage{url}
\usepackage{graphicx}
\usepackage{booktabs}
\usepackage{comment}
\usepackage{xcolor}
\usepackage{colortbl}
\definecolor{best}{gray}{0.88}
\usepackage{capt-of}
\usepackage{wrapfig}
\usepackage{float}

\title{PARA: Patch-based Adaptive multi-\\Resolution, time-Advancing and scale-\\equivariant neural hyperbolic PDE solver}

\author{
\textbf{Christopher Sven Olsson}{\normalfont \textsuperscript{1}} {\normalfont and} \textbf{Chi-Keung Tang}{\normalfont \textsuperscript{2}} \\
\textsuperscript{1}Department of Mechanical and Aerospace Engineering \\
\textsuperscript{2}Department of Computer Science and Engineering \\
The Hong Kong University of Science and Technology \\
\small \texttt{csolsson@connect.ust.hk, cktang@cse.ust.hk}
}

\iclrfinalcopy 
\begin{document}

\maketitle

\begin{abstract}
We present \textbf{PARA}, a simple and yet effective unified framework for advancing {\em multi-resolution} states of hyperbolic PDEs. By representing the spatial solution as a tree of independent local patches at varying resolutions (TreeGrid), PARA shifts structural complexity out of the neural network. The future state of each patch is predicted concurrently using a lightweight network from its {\em localized neighborhood} (stencil). Restricting the network to the stencil of a patch gives it an inductive bias towards locality while errors fall and flatten once the stencil captures the physical domain of dependence, in contrast to whole-frame models which capture the entire domain yet yield higher errors. Crucially, we introduce {\em scale normalization}, which uses the scaling symmetry of the Euler equations to make the solver scale-equivariant by construction, so a single network learns the solution map in dimensionless units. By expanding the TreeGrid into a hierarchy of dense grids, one per resolution level (MultiGrid), PARA cuts every patch with its halo into a stencil of one shape, so all levels advance in a single batched tensor operation. On the $\gamma = 1.4$ subset of the Well's challenging compressible Euler benchmark, our symmetry-driven, patch-based approach achieves exceptional accuracy and generalization across spatial resolutions, 
outperforming whole-frame single-resolution SOTA neural solvers in one-step accuracy and in autoregressive rollouts under identical capacity restrictions. Without retraining, PARA also generalizes to an unseen flow, the Kelvin-Helmholtz instability.
\end{abstract}

\section{Introduction}
Numerical simulations of Partial Differential Equations (PDEs) underpin foundational domains in engineering and science across a wide range of scales, from aerodynamics to climate modeling and astrophysics. While classical numerical solvers provide robust convergence guarantees, their massive computational cost at fine grid resolutions limits their utility in real-time or outer-loop optimization workflows. Consequently, as deep learning spread through the sciences~\citep{lecun2015deep, brunton2020mlfm}, data-driven techniques such as Fourier Neural Operators (FNOs) \citep{li2021fno} and vision-transformer variants \citep{herde2024poseidon, hao2024dpot}, have emerged to bypass the limitations of traditional solvers.

Despite their rapid advancement, these solvers take the whole frame as input and encounter a structural mismatch when modeling hyperbolic conservation laws, such as the Euler equations of inviscid compressible flow. Information in a hyperbolic system travels along characteristics at finite speed, so the state of a region one step ahead depends only on a bounded neighborhood, its domain of dependence. A whole-frame solver nevertheless takes the entire frame as input, of which the relevant neighborhood of each local output is a small and state-dependent fraction. The network must therefore learn two tasks at once, the state-dependent filtering of the relevant input and the solution map itself, at a cost that scales with the resolution of the whole domain.

A second mismatch concerns resolution. Physical systems carry features across orders of magnitude in scale, sharp shocks besides smooth expansions, and these features are not uniformly distributed. A single tensor representation of the solution must either be as fine everywhere as its finest feature or under-resolve it, so the cost of a solution is set by the size of the domain rather than by the features it contains. Adaptive multi-resolution neural solvers address this by advancing evolving meshes with graph networks \citep{pfaff2021graph, perera2024multiscale} or by tokenizing transient tree views of a uniform array \citep{xu2025amrtransformer,zhao2026meshtok}, but they couple the multi-resolution representation to the network, so the network must be designed around that representation.

A third mismatch concerns scale itself. The Euler equations contain no dimensional constant, so the same physics occurs at every physical scale, and the scaling symmetry of the equations states this exactly. A neural solver normalized by dataset statistics is nevertheless tied to the dataset that set them, and it must learn from data that a rescaled state behaves as the original, an inductive bias the equations already give for free.

In this paper, we present \textbf{PARA (Patch-based Adaptive multi-Resolution time-Advancing scale-equivariant neural hyperbolic PDE solver)}, a framework that addresses the three mismatches with three design decisions. First, each region is predicted from a bounded neighborhood, a patch and its halo, whose width sets the share of patches whose domain of dependence lies inside their stencil, so the network has less state-dependent filtering to learn alongside the solution map. Second, the solution is stored as a TreeGrid, a quadtree of patches that resolves each region as finely as its own features require, so the cost of a step follows the features rather than the size of the domain. Third, the network learns in dimensionless units. Scale normalization takes its reference quantities from each stencil and conditions the network on the one dimensionless number that remains, replacing the many-to-one correspondence between physical scale and physical behavior with a one-to-one correspondence between dimensionless state and behavior, so the solver is scale-equivariant by construction.
In summary, the contributions of PARA are the following.

\noindent \textbf{Locality.} Every patch is advanced from its stencil, the patch and its halo, and a conditioning input. The halo width study of Section~\ref{sec:halo} shows the error falls as the share of patches whose domain of dependence lies inside the stencil rises, and flattens once most patches are contained. Extending the stencil to the whole frame raises the error again, higher than at any halo width from 8 to 32 cells.

\noindent \textbf{Adaptive multi-resolution.} A MultiGrid expands the TreeGrid so that every patch at every level is cut with its halo into a stencil of one shape and advanced by one network in one batch. The adaptive rollout reduces the cost of a step far more than it raises the error, and the user sets this trade-off at inference time through the refinement thresholds, without retraining (Section~\ref{sec:adaptive}). 

\noindent \textbf{Scale equivariance.} Scale normalization makes the solver equivariant under the three scale symmetries of the Euler equations, in density, time and length, by construction. Table~\ref{tab:scale} confirms the density symmetry, with the same VRMSE when every conserved field is scaled by 0.1 or 10, where statistical normalization degrades twenty and five times.

PARA is a unified framework because its three design decisions reinforce one another through the stencil. The stencil bounds the input of the network, has one shape at every level, and supplies the reference quantities of scale normalization. On the Well's compressible Euler benchmark, PARA lowers the one-step VRMSE of all four compatible local and convolutional/attention backbones, namely, U-Net, CNextU-Net, Flower and scOT, by factors of 1.2 to 2.9 against the same networks trained whole-frame on the same data. 

At first glance it might suggest that PARA merely combines classical adaptive mesh refinement (AMR) with localized neural solver. Crucially, our novelty lies in the structural synergy of these components: by mapping localized patch halos to a  MultiGrid, we  decouple the multi-resolution representation from the neural network weights. This allows standard deep learning backbones to natively inherit a strict numerical domain-of-dependence bias and exact, data-free physical scale equivariance by construction—properties that prior whole-frame or coupled graph architectures must waste model capacity to approximate.

\section{Prior work}

PARA introduces a fundamentally decoupled approach that unifies locality, adaptivity, and symmetry through the lens of a single local stencil. While existing adaptive neural operators pack multi-resolution tracking inside modified network layers—requiring specialized graph or tokenizer backbones—PARA isolates this structural complexity entirely within the grid mechanics. This allows standard, unchanged deep learning architectures to operate on uniform localized patch profiles concurrently. Furthermore, unlike prior local solvers that retain global branches, or symmetry methods that rely on loss penalties or data augmentation, PARA restricts the network's input to a bounded stencil and, with scale normalization, is scale-equivariant by construction. The stencil bounds the input, which reduces the state-dependent filtering the network must learn. It has one shape at every level, so one network advances the patches of a multi-resolution TreeGrid. It supplies the reference quantities of scale normalization, so the network learns in dimensionless units.

\noindent \textbf{Locality.} Over one step a hyperbolic solution depends only on its domain of dependence \citep{ye2024locality, cheng2025local, ovadia2026llt}, while a whole-frame solver lets every output cell depend on the entire frame, as \citep{zhang2026flowforge} note. Global receptive fields are motivated by elliptic or incompressible coupling \citep{li2020multipole, wu2026longterm, kumar2026relax, sharpe2025globe}. Prior solvers add local layers beside or after a global FNO or attention backbone \citep{liuschiaffini2024localized, kalimuthu2025loglo, wang2026lgno, ovadia2026llt, wu2026longterm}, or predict a cell or node, or the stencil weights that form it, from a local neighborhood \citep{barsinai2019ddd, maddu2021stencilnet, brandstetter2023messagepassing, zhang2026localgradient}, in some cases with the stencil radius set by the transport of one step \citep{lan2026fluxnet, zhang2026flowforge}. The local neural operator predicts a patch from the patch and a margin \citep{li2022lno}, and \citet{ye2024locality} find that a receptive range too small to cover the range of dependence may cause oscillation, while one too large loses accuracy. The hybrid solvers keep the global dependence through their global branch, and the only study of the neighborhood size against the domain of dependence \citep{ye2024locality} uses a uniform grid of smooth flows without a global baseline. PARA addresses both, with no global branch and a halo width tested against both the domain of dependence and the whole frame on flows with shocks.

\noindent \textbf{Adaptive multi-resolution.} Adaptive mesh refinement concentrates the cost where the features are \citep{berger1984adaptive, berger1989local}, and tree-based AMR keeps the patches 2:1 balanced \citep{abdi2024amr}. Neural solvers handle several scales in three ways. U-Nets \citep{ronneberger2015unet, gupta2022multiscale}, multigrid and multipole operators \citep{li2020multipole, li2025m2no, kumar2026relax} and hierarchical transformers \citep{herde2024poseidon} coarsen inside the network. Discretization-invariant operators \citep{li2021fno, kovachki2021neural, raonic2023cno, liuschiaffini2024localized} and foundation models \citep{hao2024dpot, mccabe2026walrus} serve several resolutions of a whole frame. 

Graph networks advance adaptive meshes refined by a learned sizing field \citep{pfaff2021graph}, reinforcement learning \citep{wu2023lamp} or a classical AMR solver \citep{perera2024multiscale}, and adaptive tokenizers cut a uniform frame into patches at several levels \citep{xu2025amrtransformer, zhao2026meshtok}. The coarsening networks and resolution-invariant operators represent each sample at one resolution over the whole domain, so they cannot resolve one region more finely than another. The graph-based solvers adapt, but run the network on the adaptive mesh itself, whose size and connectivity change with the layout. AMR-Transformer \citep{xu2025amrtransformer} and MeshTok \citep{zhao2026meshtok} adapt only the input, rebuilding their tree every step while the stored state stays on the uniform grid, so the state itself never adapts. PARA adapts the stored state, the TreeGrid, and still gives the network an input of one shape, the stencil, so an off-the-shelf backbone such as a U-Net or a windowed transformer advances every level in one batch.

\noindent \textbf{Scale symmetry.} The Well normalizes each field by statistics of its training split \citep{ohana2025well}, and MPP \citep{mccabe2023mpp} and Walrus \citep{mccabe2026walrus} take statistics from the input history. Rescaled training samples \citep{brandstetter2022lie, mialon2024ssl} or a symmetry penalty \citep{akhoundsadegh2023lie} teach the scaling symmetry. \citet{li2025scale} feed a rescaled PDE coefficient, \citet{villar2023dimensionless} divide the inputs by supplied units, \citet{horie2024fluxgnn} divide by the mesh ratio inside every layer, and \citet{shumaylov2025lielac} canonicalize each input by an optimization over the group. Statistical scales carry no units, lose the ratios between fields and tell the network nothing about the time step. Taught symmetry holds only as far as the data or the penalty enforce it, and built-in symmetry needs a coefficient, units or a mesh ratio supplied with the input, or an optimization per input. PARA takes its reference quantities from each stencil, so the symmetry holds by construction with nothing supplied, and the network is conditioned on the one dimensionless number left.

\section{Method}
The domain is periodic and discretized into cells. We describe the 2D case. The extension to 3D replaces squares with cubes, four children with eight, and quadtree with octree. Table~\ref{tab:notation} in Appendix~\ref{app:notation} lists the symbols of this section.

\begin{figure}[t]
\begin{center}
\includegraphics[width=0.99\linewidth]{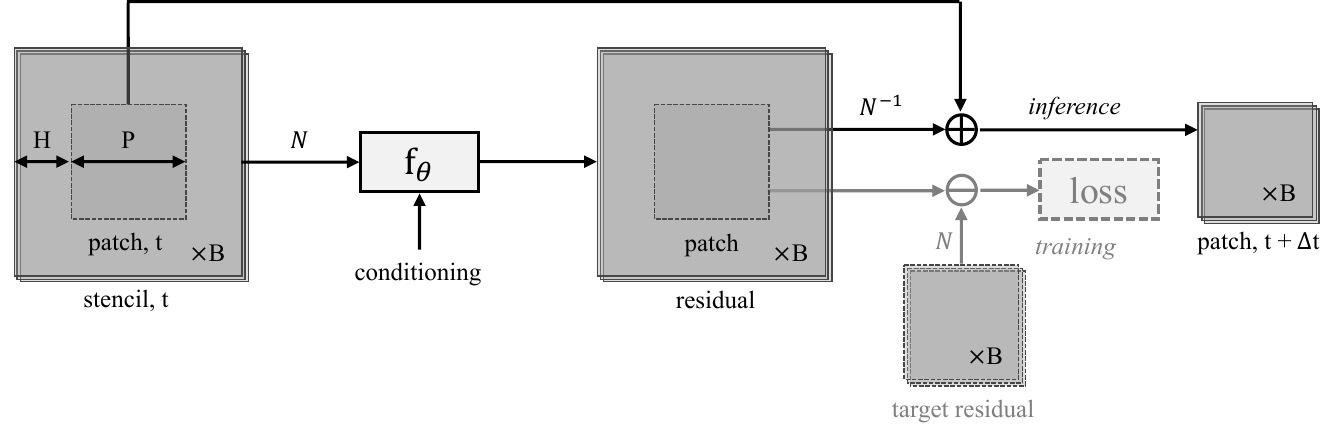}
\end{center}
\vspace{-0.2in}
\caption{\textbf{One step of PARA}. $N$ is the normalization and $N^{-1}$ its inverse, and the conditioning depends on $N$ (Section~\ref{sec:scale}). $\times B$ marks a batch of $B$ stencils processed concurrently.}
\label{fig:objective}
\vspace{-0.2in}
\end{figure}

\label{sec:objective}
The network $f_\theta$ maps a normalized stencil and conditioning (Section~\ref{sec:scale}) to its normalized residual, the change of the stencil from $t$ to $t+\Delta t$, from which the residual patch $r$ is sliced for training or inference (Figure~\ref{fig:objective}). A patch is a square block of $P\times P$ cells at one resolution level, holding the physical state of the $C$ fields over the area it covers. The stencil is a patch with a band of width $H$ cells wrapped around it, referred to as its halo.

The network is trained on the mean square error between the residual patch $r$ and the target residual, the difference between the ground truth patches at $t$ and $t+\Delta t$ passed through $N$. Both the stencils and the target residuals are cut from the MultiGrid (Section~\ref{sec:multigrid}). At inference, the next patch state is $u(t+\Delta t) = u(t) + N^{-1}(r)$, where $N^{-1}$ returns $r$ to physical units.

\subsection{Scale Normalization}
\label{sec:scale}
We compare two normalizations $N$, statistical normalization, the z-score used by the Well~\citep{ohana2025well}, and scale normalization, which we propose. Both bring the fields to comparable magnitudes, since fields of unequal scale make the loss ill-conditioned~\citep{lecun1998efficient} and let the largest field dominate the mean square error. Statistical normalization maps each input field $u_c$ to $(u_c - \mu_c)/\sigma_c$, with $\mu_c$ and $\sigma_c$ its mean and standard deviation over the training split, and $N^{-1}$ returns the residual as $\sigma_c\,r_c$, the mean canceling in the difference. The corresponding conditioning is the level of the stencil, one-hot encoded with one channel per level.

Scale normalization uses the scaling symmetry of the Euler equations, which contain no dimensional constants and admit independent dilations of length, time and density (Appendix~\ref{app:scale}). Three dimensionally independent reference quantities of the stencil therefore make the fields dimensionless, the mean density $\bar{\rho}$, the side length $L_s$ and the energy speed $U_E = \sqrt{\bar{E}/\bar{\rho}}$, with $\bar{E}$ the mean total energy density. $N$ maps the fields to $\rho/\bar{\rho}$, $\mathbf{m}/(\bar{\rho}\,U_E)$ and $E/(\bar{\rho}\,U_E^2)$. Each input channel is then multiplied by a constant $k_c^{\mathrm{in}}$ and the residual by $k_c^{\mathrm{out}}$. Both are one in the data-free variant, and in the data-derived variant each is the reciprocal of that channel's spread over the training split. $N^{-1}$ divides the residual by $k_c^{\mathrm{out}}$ and multiplies it by $\bar{\rho}$, $\bar{\rho}\,U_E$ or $\bar{\rho}\,U_E^2$. The corresponding conditioning is the one dimensionless number left, $\tau = U_E \Delta t / L_s$, the fraction of the stencil a signal crosses in one step, supplied as one input channel constant over the stencil. Appendix~\ref{app:extensions} gives the reference quantities for three other hyperbolic PDEs, validating how scale normalization extends to them.

\subsection{MultiGrid}
\label{sec:multigrid}
\begin{figure}[h]
\begin{center}
\includegraphics[width=0.95\linewidth]{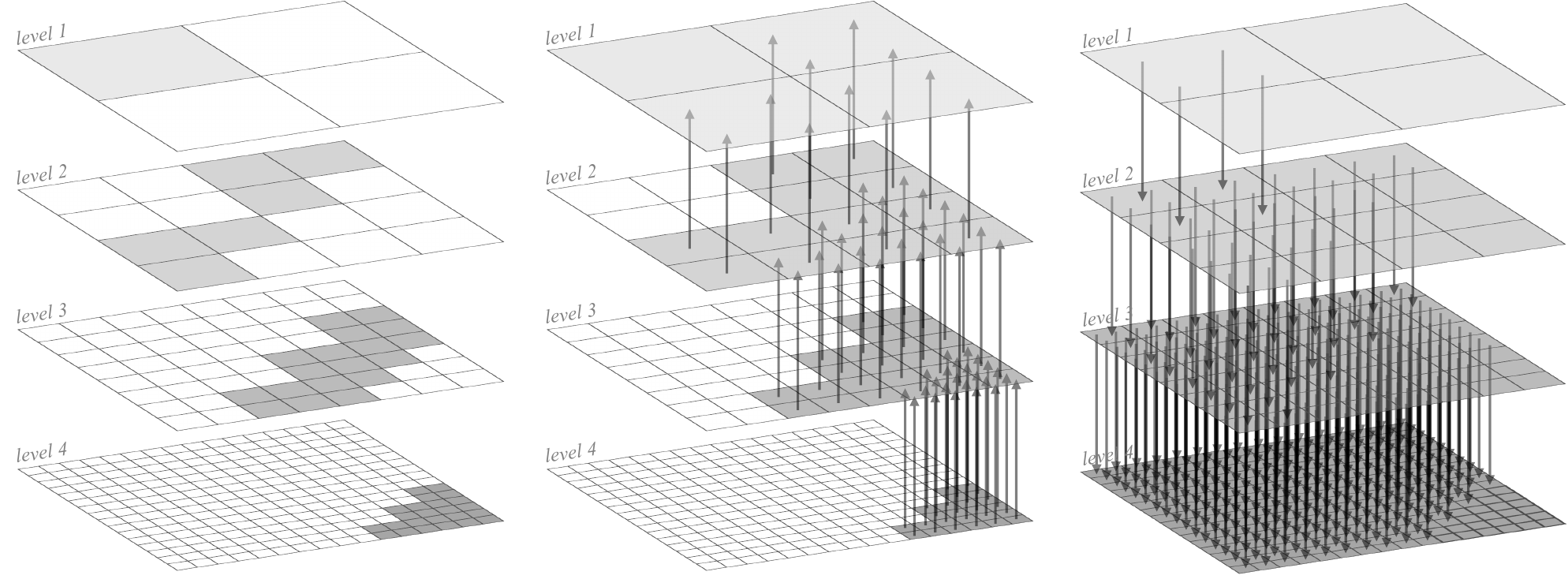}
\end{center}
\caption{\textbf{Building  MultiGrid from TreeGrid with $L = 4$ levels.}
Left,  patches are placed into the grid of their level, shaded.
Middle, restriction fills the coarser levels from the finer ones.
Right, prolongation fills the finer levels from the coarser ones.
Arrows show the direction of data flow.}
\vspace{-0.2in}
\label{fig:multigrid}
\end{figure}

A MultiGrid is a hierarchy of $L$ dense grids, one per resolution level, each representing the whole solution. Level 1 is the coarsest and level $L$ the finest, and each level doubles the resolution of the previous one along each axis. A MultiGrid is built from a TreeGrid in three steps (Figure~\ref{fig:multigrid}). Each patch of the TreeGrid is placed in the grid of its level. Restriction then fills the empty cells of the coarser levels, from fine to coarse, with the average of their four child cells. Prolongation fills the remaining empty cells, from coarse to fine, with a minmod-limited linear reconstruction from their parent cells (Appendix~\ref{app:transfer}). Unlike bilinear interpolation, this reconstruction preserves cell averages and introduces no artificial extrema near shocks. Restriction and prolongation never overwrite a placed patch.

The stencils and patches are sliced from the completed levels for training or inference. Each level is cut at stride $P$ into patches, where each patch with its halo of width $H$ into a stencil. Every stencil has the shape $(C, P+2H, P+2H)$ regardless of its level, so stencils of different levels can share a batch. For training, a MultiGrid is built from each frame of a pair $(t, t+\Delta t)$. The stencils of every level are cut from the first and their target patches from the second. Each frame pair therefore yields samples at every resolution, data augmentation that conserves mass, momentum and energy. For inference, a MultiGrid is built from the TreeGrid at $t$, and only the stencils of the TreeGrid's patches are cut and advanced. 

\begin{wrapfigure}{r}{0.5\textwidth}
\vspace{-0.5in}
  \centering
\includegraphics[width=0.7\linewidth]{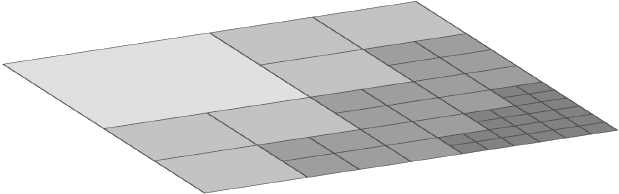}
\caption{\textbf{A TreeGrid with four resolution levels, collapsed onto the
domain.} Each non-overlapping patch is drawn at its own resolution, darker shades
are finer levels.}
\label{fig:treegrid}
\end{wrapfigure}

\subsection{TreeGrid}
\label{sec:treegrid}
A TreeGrid is a multi-resolution solution, represented by a pair of lists per resolution level, one holding the patches and the other their positions in the grid of that level, which together form its layout. All the patches across the levels cover the domain without overlap (Figure~\ref{fig:treegrid}), and a patch at level $l$ covers the same region as four patches at level $l+1$. During training, a TreeGrid is built from each uniform fine frame of the training data, with every patch at the finest level $L$. During inference, the predicted patches form the TreeGrid at $t+\Delta t$, the input of the next autoregressive step.

\subsection{Adaptive rollout}
\label{sec:adaptive}
Every PARA model is trained on the stencils of every level of the MultiGrid (Section~\ref{sec:multigrid}), so it can advance a TreeGrid of any layout without retraining. During an adaptive rollout, a new layout is chosen at every step. On the finest level of the MultiGrid, a pointwise score is computed as the gradient magnitude of the product of density and pressure, $\rho p$, by central differences, divided by its maximum over the frame. Over each patch, the maximum pointwise score becomes the indicator score. A threshold is a user-specified tuple of $L - 1$ ascending values that assigns each patch one of the $L$ levels, a triple for the four levels used here. A patch is assigned level 1 if its indicator score is below the first value, level 4 if it is above the third, and level 2 or 3 if it lies between the first and second or the second and third. Four patches merge into one coarser patch only when every finest patch they cover is assigned that coarser level or a coarser one, and neighboring patches differ by at most one level. The two rules are applied until the layout no longer changes. The stencils of the new layout are cut from the MultiGrid and advanced, and their predicted patches form the next TreeGrid.

\section{Experiments}
We use only the $\gamma = 1.4$ subset of the Well's compressible Euler dataset~\citep{ohana2025well}, $512^2$ frames of two-dimensional flows with shocks. We focus on this subset instead of all $\gamma$ values to decouple learning the solution map from identifying $\gamma$ (Appendix~\ref{app:data}). We use four backbones at about 17\,M parameters, the U-Net~\citep{ronneberger2015unet}, CNextU-Net~\citep{ohana2025well}, Flower~\citep{muser2026flowers} and scOT~\citep{herde2024poseidon}. Each network is trained on the same data in its whole-frame and PARA forms. The whole-frame form predicts the next frame, and the PARA form the residual of each patch. Model performance is the mean of the Well's VRMSE over the test set, on the $512^2$ grid. The experimental setup is detailed in Appendix~\ref{app:experiment}.

\subsection{PARA against whole-frame baselines}
\label{sec:PARAvsWhole}

\noindent\textbf{One step.} PARA lowers the one-step VRMSE of every backbone, by a factor of 2.9 for the U-Net down to 1.2 for Flower (Table~\ref{tab:1stepVRMSE}). The PARA U-Net reaches the lowest error, 0.0126. Appendix~\ref{app:vrmse_map} gives the error of every test trajectory and frame. PARA's gain over the whole frame holds under either training procedure (Table~\ref{tab:recipe_control}). We attribute the gain of every backbone to the PARA framework, in which the stencil reduces the filtering the network must learn and the MultiGrid creates training samples at every level from each frame, a form of data augmentation. By contrast, a whole-frame network, whose receptive field is far wider than the domain of dependence (Appendix~\ref{app:architecture}), must learn for every output cell which input cells form its domain of dependence. Flower gains least, likely because its warps already do part of this filtering by sampling the frame locally along a learned displacement.

\begin{table}[t]
\small
\caption{\textbf{One-step VRMSE on compressible Euler.} Top, each network trained whole-frame and inside PARA ($P = 32$, $H = 16$), both with statistical normalization and each under its own training procedure (Appendix~\ref{app:training_procedure}), on the same $\gamma = 1.4$ data and epochs, with one input frame. Bottom, published results on all ten $\gamma$ values for reference, with the input frames per row. Lower is better. Parameters are rounded to 0.1\,M, at which both forms match, exact counts in Table~\ref{tab:WholeVsPARA_detail}.}
\label{tab:1stepVRMSE}
\begin{center}
\begin{tabular}{lrrrr}
\toprule
Backbone & Parameters & Whole frame & PARA & Ratio \\
\midrule
U-Net 4                               & 17.5\,M & 0.0366 & \cellcolor{best}\textbf{0.0126} & 2.9\\
CNextU-Net                              & 18.6\,M & 0.0372  & \cellcolor{best}\textbf{0.0150} & 2.5 \\
Flower~\citep{muser2026flowers}       & 17.3\,M & 0.0292  & \cellcolor{best}\textbf{0.0248} & 1.2\\
scOT~\citep{herde2024poseidon}        & 17.7\,M & 0.0563 & \cellcolor{best}\textbf{0.0354} & 1.6 \\
\midrule
CNextU-Net, 4 frames~\citep{ohana2025well}  & 15--20\,M & 0.1531 & -- & -- \\
U-Net, 4 frames~\citep{ohana2025well}       & 15--20\,M & 0.1834 & -- & -- \\
Walrus, 6 frames~\citep{mccabe2026walrus}    & 1.29\,B & 0.0194 & -- & -- \\
Poseidon-L, 1 frame~\citep{mccabe2026walrus} & 628\,M & 0.0142 & -- & -- \\
Flower-Tiny, 4 frames~\citep{muser2026flowers} & 17.3\,M & 0.0160 & -- & -- \\
Flower-Small, 4 frames~\citep{muser2026flowers} & 69.3\,M & 0.0124 & -- & -- \\
Flower-Medium, 4 frames~\citep{muser2026flowers} & 155.8\,M & 0.0108 & -- & -- \\
\bottomrule
\end{tabular}
\end{center}
\vspace{-0.2in}
\end{table}

\noindent \textbf{Rollout.}  Stepping patch by patch accumulates less error than stepping the whole frame (Table~\ref{tab:rollout}). For the U-Net the gain grows from a factor of 2.9 in one step to 5.9 over frames 1 to 20, and narrows to 4.2 over the longer rollout of frames 21 to 60. The exception is the PARA scOT over frames 1 to 20, which diverges on trajectories 17, 18 and 20. Its mean of 1.46 lies above the whole frame at 0.634, while its median of 0.178 lies below the whole-frame median of 0.624 (Table~\ref{tab:rollout_median}).

\begin{table}[t]
\small
\caption{\textbf{Rollout VRMSE on compressible Euler.} Top, the networks of Table~\ref{tab:1stepVRMSE}, every prediction fed back as the next input. Frames 1 to 20 are rolled out from the ground truth at frame 0, and frames 21 to 60 from the ground truth at frame 20. Bottom, published results on all ten $\gamma$ values for reference, reported for frames 1 to 20 only. Lower is better. Table~\ref{tab:rollout_median} gives the medians.}
\label{tab:rollout}
\begin{center}
\begin{tabular}{lrrrr}
\toprule
 & \multicolumn{2}{c}{Frames 1--20} & \multicolumn{2}{c}{Frames 21--60} \\
\cmidrule(lr){2-3} \cmidrule(lr){4-5}
Model & Whole frame & PARA & Whole frame & PARA \\
\midrule
U-Net      & 0.651 & \cellcolor{best}\textbf{0.110} & 0.761 & \cellcolor{best}\textbf{0.180} \\
CNextU-Net & 0.700 & \cellcolor{best}\textbf{0.144} & 0.830 & \cellcolor{best}\textbf{0.222} \\
Flower     & 0.207 & \cellcolor{best}\textbf{0.169} & 0.320 & \cellcolor{best}\textbf{0.297} \\
scOT       & \cellcolor{best}\textbf{0.634} & 1.46  & 0.770 & \cellcolor{best}\textbf{0.300} \\
\midrule
Flower-Tiny, 4 frames~\citep{muser2026flowers}   & 0.1114 & -- & -- & -- \\
Flower-Small, 4 frames~\citep{muser2026flowers}  & 0.0850 & -- & -- & -- \\
Flower-Medium, 4 frames~\citep{muser2026flowers} & 0.0739 & -- & -- & -- \\
\bottomrule
\end{tabular}
\end{center}
\vspace{-0.2in}
\end{table}

\subsection{Halo width}
\label{sec:halo}
\begin{figure}[t]
\begin{minipage}[t]{0.5\linewidth}
\vspace{0pt}
\centering
\captionof{table}{\textbf{Halo width $H$ against the stencil's coverage of the domain of dependence and the one-step VRMSE.} The PARA U-Net of Table~\ref{tab:1stepVRMSE}, trained for ten epochs instead of forty. $S$ is the stencil size in cells, $c$ the fraction of training patches whose domain of dependence lies inside the stencil, and $m$ the reaching cells outside the stencil as a fraction of the stencil's cells. Rows with $H > 16$ train on levels 2 to 4 only, since their stencil exceeds the 64 cells of level 1, which leaves the level-4 score comparable. The last row is the whole-frame U-Net of Table~\ref{tab:1stepVRMSE}.}
\label{tab:H_ablation}
\vspace{0.20in}
\small
\begin{tabular}{lrrrr}
\toprule
$H$ & $S$ & $c$ (\%) & $m$ (\%) & VRMSE\\
\midrule
0  & $32^2$ & 0    & 137    & 0.1080\\
8  & $48^2$ & 5.2  & 16.1   & 0.0289\\
16 & $64^2$ & 81.5 & 1.33   & 0.0167\\
24 & $80^2$ & 95.0 & 0.090  & 0.0151\\
32 & $96^2$ & 99.5 & 0.0037 & 0.0150\\
\midrule
frame & $512^2$ & 100 & 0 & 0.0366\\
\bottomrule
\end{tabular}
\end{minipage}\hfill
\begin{minipage}[t]{0.46\linewidth}
\vspace{0pt}
\centering
\includegraphics[width=0.80\linewidth]{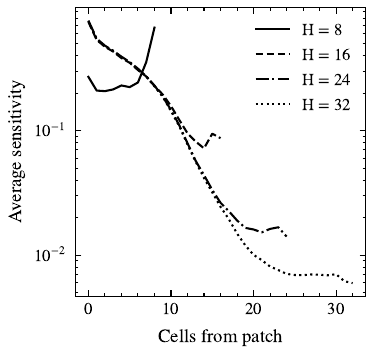}
\vspace{-0.2in}
\caption{\textbf{Sensitivity falls with distance from the patch, the same for every $H \geq 16$.} The sensitivity of the PARA U-Nets of Table~\ref{tab:H_ablation} is the absolute gradient of the patch residual's $L_1$ norm with respect to each input cell, averaged over the four input fields (Figure~\ref{fig:sensitivity_maps}). Each curve averages the level-4 sensitivity over the square ring of cells at each distance $r$ from the patch edge, one curve per halo width $H$, and ends at its halo edge.}
\label{fig:sensitivity_halo}
\end{minipage}
\vspace{-0.2in}
\end{figure}

\noindent \textbf{Coverage.} Prediction performance saturates with the stencil's coverage of the domain of dependence, but degrades at the whole-frame extreme (Table~\ref{tab:H_ablation}). As the halo width increases from 0 to 32 cells at every level, the one-step VRMSE at level 4 drops and then flattens, and it rises again when the stencil is the whole frame, even with four times the training epochs. To understand this, we compute two measures from the training data. $c$ is the fraction of training patches whose domain of dependence lies inside the stencil, and $m$ counts the cells outside the stencil that reach the patch, as a percentage of the cells in the stencil. The dependence map visualizes $m$ beside the density and the signal speed of the frame (Figure~\ref{fig:dependence_map}). As $H$ grows, $c$ saturates toward 100 percent and $m$ decays toward zero, so beyond $H = 16$ a wider halo adds little information. We therefore use $H = 16$ throughout the paper, which covers the signal reach of most patches, a median of 12.1 cells and a 90th percentile of 17.9 (Table~\ref{tab:reach}). 

\noindent \textbf{Sensitivity.} The network learns the typical extent of the domain of dependence and weights its input by it (Figure~\ref{fig:sensitivity_halo}). The sensitivity of the patch residual to an input cell falls by an order of magnitude over the first 16 cells from the patch, about the distance a signal travels in one step (Table~\ref{tab:reach}). From $H = 16$ the curves of different halo widths coincide where they overlap, so a wider halo does not change how the network weights a cell at a given distance. At $H = 8$, where the stencil holds the domain of dependence of only 5 percent of patches, the sensitivity instead rises toward the stencil edge, as the network leans on the boundary of what it sees. The stencil therefore reduces the filtering but does not remove it, and the network still learns which cells of the stencil matter.

\subsection{Scale Normalization}

Scale normalization makes the PARA U-Net scale-equivariant without loss of accuracy, while statistical normalization does not (Table~\ref{tab:scale}). Under the three scale symmetries of the Euler equations, in density, time and length, rescaling the current state rescales the next state in the same way. An equivariant predictor rescales its prediction in the same way, so the error of each field and the standard deviation of its ground truth scale by the same factor, and their ratio, the VRMSE, is unchanged. We test all three, each with a factor $a$ (Appendix~\ref{app:scale_test}). The density scaling multiplies every conserved field by $a$. The time scaling divides the time step by $a$ and multiplies the momentum by $a$ and the total energy by $a^2$. The length scaling multiplies the cell size by $a$, the momentum by $a$ and the total energy by $a^2$. The one-step VRMSE of both scale variants is unchanged to four digits under all three scalings. Under the density scaling, the one-step VRMSE varies by 0.064 percent for the data-free variant and 0.010 percent for the data-derived variant, below the 0.11 percent the data-free variant varies between two training seeds (Table~\ref{tab:seeds}). By contrast, the error of statistical normalization rises twenty times at $a = 0.1$ and five times at $a = 10$ under the density scaling, and more than a hundred times under the time and length scalings, since its fixed statistics no longer describe the input. At the original scale, $a = 1$, both scale variants have a lower error than statistical normalization, by five and eight percent.

\begin{table}[t]
\centering
\caption{\textbf{Scale normalization is equivariant under density, time and length scaling, statistical normalization is not.} One-step VRMSE of the PARA U-Net of Table~\ref{tab:1stepVRMSE} at level 4 on the test split, with the input and the truth scaled by $a$. Rows differ only in the normalization and its conditioning (Section~\ref{sec:scale}).}
\label{tab:scale}
\small
\begin{tabular}{lrrrrrrr}
\toprule
& & \multicolumn{2}{c}{Density} & \multicolumn{2}{c}{Time} & \multicolumn{2}{c}{Length} \\
\cmidrule(lr){3-4} \cmidrule(lr){5-6} \cmidrule(lr){7-8}
Normalization & $a = 1$ & $a = 0.1$ & $a = 10$ & $a = 0.1$ & $a = 10$ & $a = 0.1$ & $a = 10$ \\
\midrule
Statistical, level channels & 0.0126 & 0.2511 & 0.0585 & 5.7131 & 2.1002 & 5.7131 & 2.1002 \\
Scale, data-free, $\tau$    & 0.0120 & 0.0120 & 0.0120 & 0.0120 & 0.0120 & 0.0120 & 0.0120 \\
Scale, data-derived, $\tau$ & \cellcolor{best}\textbf{0.0116} & \cellcolor{best}\textbf{0.0116} & \cellcolor{best}\textbf{0.0116} & \cellcolor{best}\textbf{0.0116} & \cellcolor{best}\textbf{0.0116} & \cellcolor{best}\textbf{0.0116} & \cellcolor{best}\textbf{0.0116} \\
\bottomrule
\end{tabular}
\vspace{-0.2in}
\end{table}

\subsection{Adaptive Refinement}
\begin{figure}[t]
\centering
\includegraphics[width=0.88\linewidth]{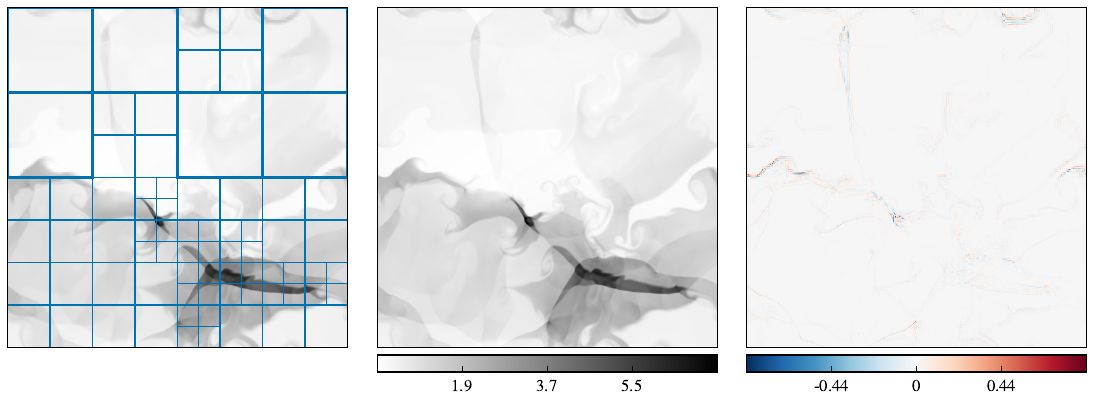}\\[0pt]
\includegraphics[width=0.88\linewidth]{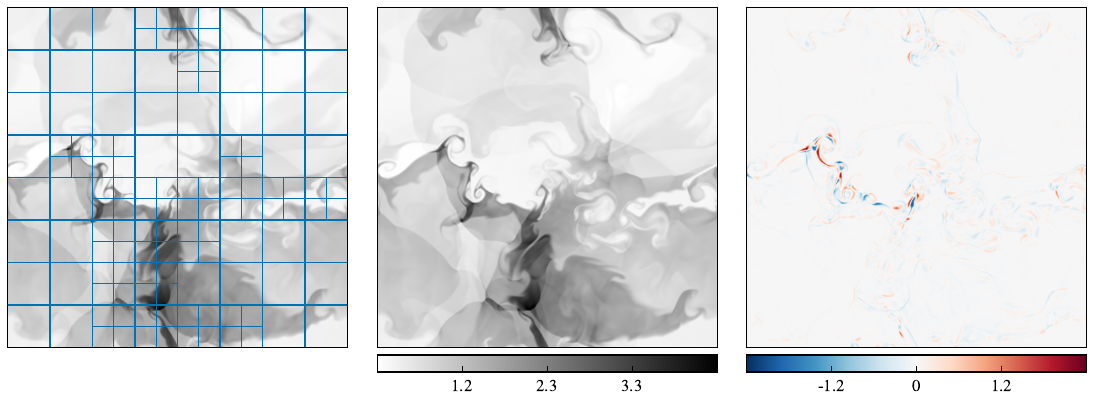}\\[0pt]
\includegraphics[width=0.88\linewidth]{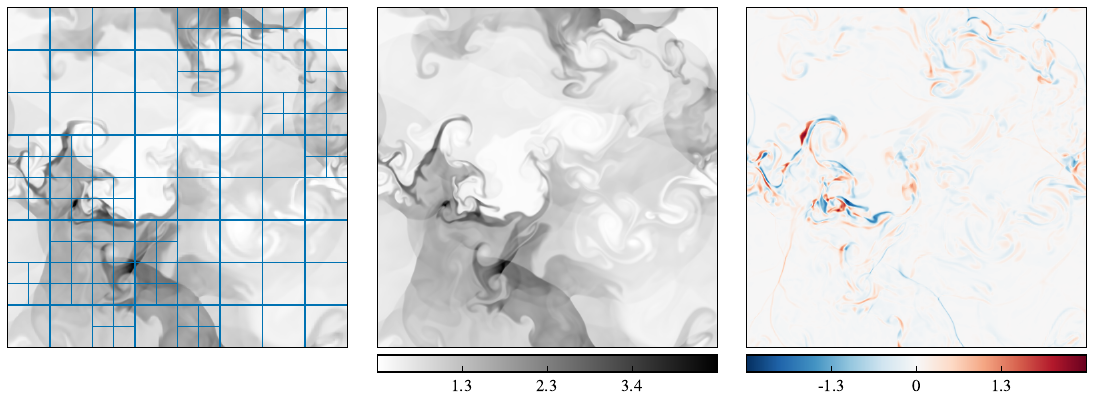}
\vspace{-0.1in}
\caption{\textbf{An adaptive rollout.} Density of the scale-normalized U-Net on test trajectory 17 at frames 21, 30 and 40, top to bottom, rolled out from the ground truth at frame 20 at threshold 1. Left, the prediction with its layout. Middle, the ground truth. Right, their difference. Frames 1 to 20 are in Figure~\ref{fig:adaptive_0_20}.}
\label{fig:adaptive_example}
\vspace{-0.3in}
\end{figure}

\noindent \textbf{Cost.} Adaptive rollouts cut the cost of a step at a small rise in error, without retraining (Table~\ref{tab:adaptive}). At threshold 1 the statistical U-Net advances 0.44 of the uniform stencils over frames 1 to 20 for 5.5 percent more error, and thresholds 2 and 3 trade error for cost smoothly, down to 0.22 of the stencils for 23 percent more error at threshold 3. Over frames 21 to 60, the flow features spread out from the discontinuous initial conditions and need more stencils to represent, 0.51 of the uniform grid against 0.44 over frames 1 to 20 (Figure~\ref{fig:adaptive_example}). The stencil count carries over to wall clock, at 0.5 to 0.6\,ms per stencil in the forward pass. Over frames 21 to 60 a step of the scale-normalized U-Net takes 77, 49 and 33\,ms at thresholds 1, 2 and 3, against 152\,ms on the uniform grid and 90\,ms for the whole-frame U-Net. PARA's own operations are a fixed cost of about 5\,ms per step (Appendix~\ref{app:inference}). The thresholds are free parameters, so a user can set the balance between cost and error for the task at hand. 

\noindent \textbf{Stability.} The uniform rollout of the scale-normalized U-Net diverges on the fastest trajectory, 17, over frames 1 to 20, which lifts its mean to 3.475 against a median of 0.065, while none of its adaptive rollouts does (Table~\ref{tab:adaptive}, Figure~\ref{fig:scale_divergence}). Trajectory 17 has the fastest signals of the test set, up to 55.5 cells a step against the halo of 16 (Figure~\ref{fig:error_follows}). With half the time step, its rollout VRMSE at frame 20 falls from 1364 to 0.523 (Appendix~\ref{app:temporal_adaptive}).

\begin{table}[t]
\centering
\caption{\textbf{Adaptive rollout.} 
Rollout VRMSE of the statistical and scale-normalized PARA U-Nets on the test split, averaged as in Table~\ref{tab:rollout}, on the uniform grid and on adaptive layouts at three thresholds (Section~\ref{sec:adaptive}), threshold 1 with the values 0.01, 0.05, 0.15, threshold 2 with 0.02, 0.1, 0.3, and threshold 3 with 0.05, 0.2, 0.5. The row stencils per step gives the mean number of stencils the network advances each step, 256 on the uniform grid. The uniform rollout of the scale-normalized U-Net diverges on one trajectory, 17, over frames 1 to 20, with a median of 0.065, while none of its adaptive rollouts does.
}
\label{tab:adaptive}
\small
\begin{tabular}{llrrrr}
\toprule
Network & frames & uniform & threshold 1 & threshold 2 & threshold 3 \\
\midrule
U-Net       & 1--20  & \cellcolor{best}\textbf{0.110} & 0.116 & 0.124 & 0.135 \\
U-Net scale & 1--20  & 3.475 & \cellcolor{best}\textbf{0.101} & \cellcolor{best}\textbf{0.108} & \cellcolor{best}\textbf{0.116} \\
U-Net       & 21--60 & 0.180 & 0.201 & 0.218 & 0.232 \\
U-Net scale & 21--60 & \cellcolor{best}\textbf{0.171} & \cellcolor{best}\textbf{0.176} & \cellcolor{best}\textbf{0.191} & \cellcolor{best}\textbf{0.207} \\
\midrule
stencils per step & 1--20  & 256 & 112 (0.44x) & 79 (0.31x) & 56 (0.22x) \\
stencils per step & 21--60 & 256 & 130 (0.51x) & 86 (0.34x) & 59 (0.23x) \\
\bottomrule
\end{tabular}
\vspace{-0.2in}
\end{table}

\subsection{{Generalization to an unseen flow}}
\begin{figure}[t]
\centering
\includegraphics[width=0.86\linewidth]{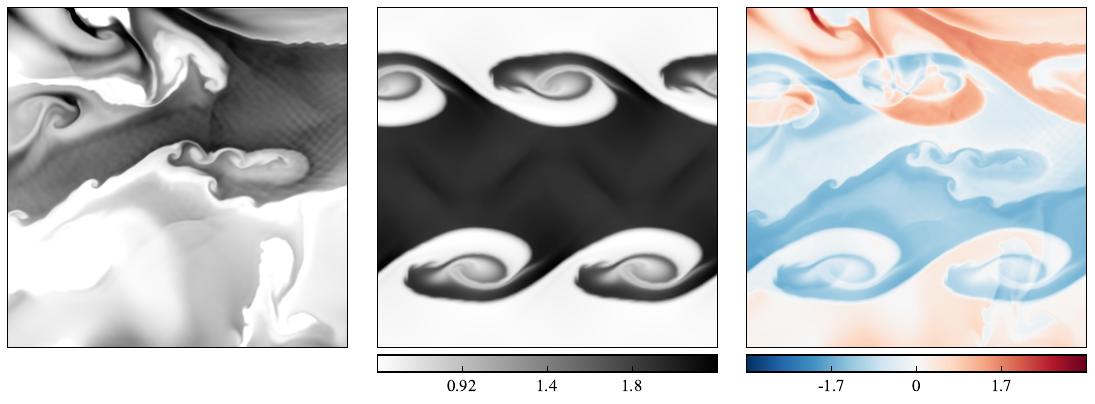}\\[0pt]
\includegraphics[width=0.86\linewidth]{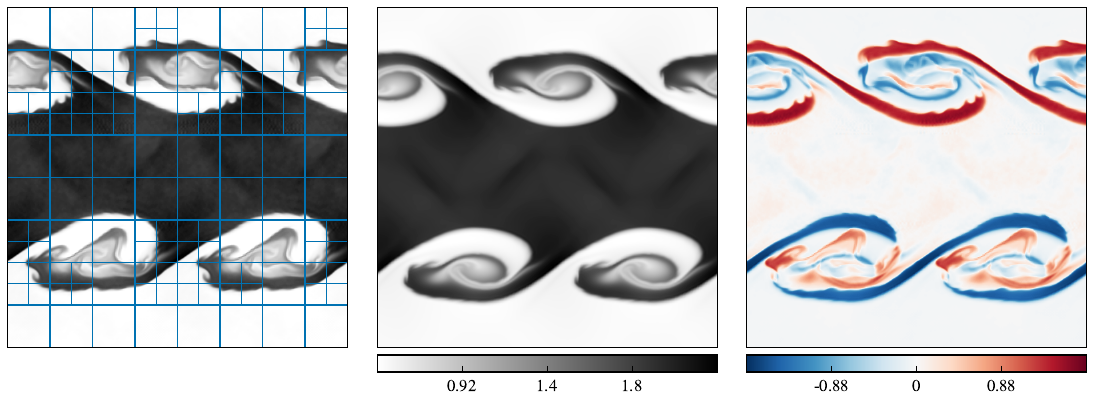}
\vspace{-0.15in}
\caption{
        \textbf{Kelvin-Helmholtz instability, unseen in training.} Density at step 100 of a rollout from the initial condition of \cite{andres2021kh}. Top, the whole-frame U-Net. Bottom, the PARA U-Net  with scale normalization on an adaptive layout at threshold 3. Left, the prediction. Middle, the DGSEM solution, the common reference for both models. Right, their difference. Table~\ref{tab:kh} in Appendix~\ref{app:kh} gives the errors and costs.
        }
\label{fig:kh}
\vspace{-0.25in}
\end{figure}

Without retraining or fine-tuning, the scale-normalized PARA U-Net generalizes to a flow absent from the training set, the Kelvin-Helmholtz instability, while the whole-frame U-Net does not (Figure~\ref{fig:kh}, Appendix~\ref{app:kh}). The classical DGSEM solver Trixi.jl~\citep{ranocha2022adaptive} and the neural solvers start from the same initial condition on a periodic unit square, that of \cite{andres2021kh}. The whole-frame and PARA U-Nets roll out from this initial condition autoregressively for 100 steps. The PARA U-Net is run on the uniform layout and at thresholds 1, 2 and 3. The DGSEM solution serves as the common reference. Both neural solvers were trained on the Well's data generated from Clawpack~\citep{ohana2025well}, a different solver, so we do not expect their predictions to match the DGSEM solution exactly. Instead, we compare the whole-frame and PARA U-Nets with each other by their VRMSE against this reference, and both with the classical solver in terms of wall clock (Table~\ref{tab:kh}). We also score persistence, the initial frame used as the prediction at every step. The whole-frame U-Net is worse than persistence, and by step 100 its VRMSE is 3.19 against 0.97. The PARA U-Net at threshold 3 is below persistence at every step shown in Table~\ref{tab:kh} and ends at 0.55. The Kelvin-Helmholtz flow is new as a whole, but its shear layers and rolled-up vortices also arise in the Euler multi-quadrant training set, so the PARA U-Net can reuse them at the scale of a stencil. At threshold 3 the PARA U-Net advances 134 stencils per step on average, against 256 on the uniform layout, and a step takes 78\,ms. The whole-frame U-Net takes 90\,ms per step, and the DGSEM solver 932\,ms per frame on a 16-core CPU. Appendix~\ref{app:kh} gives the solver setup, the initial condition, the hardware and the costs of all configurations.

\section{Conclusion}

In this paper, we introduced {\bf PARA}, a patch-based, symmetry-driven framework for hyperbolic PDEs. By shifting multi-resolution tracking to a patch tree, PARA eliminates network complexity and enables single-batch operations. Localized stencils enforce an inductive bias toward the domain of dependence, so the network learns the local structure of the equations and reuses it across patches and flows. Furthermore, our scale normalization embeds physical symmetries directly into the solver, guaranteeing scale equivariance. {\bf PARA} outperforms whole-frame baselines in one-step accuracy for every backbone on the two-dimensional Riemann problems of the compressible Euler benchmark with periodic boundary conditions, at $\gamma = 1.4$. It also generalizes to one unseen flow, the Kelvin-Helmholtz instability, over an autoregressive rollout of 100 steps. Extending this patch-based framework to other PDEs offers fruitful future work. For instance, compressible Navier-Stokes equations keep the convective terms of the Euler equations while introducing viscosity, which could be incorporated into our scale normalization via additional Reynolds-number conditioning. Conversely, for globally coupled systems such as incompressible flows, encoding the global structure in the conditioning could let PARA still predict each patch from its stencil. Finally, the uniform rollout of the scale-normalized U-Net diverges on the fastest test trajectory, and halving the time step removes the divergence.

\subsection*{AI use statement}
In this work, we used generative AI tools for helping refine conceptual frameworks, formulating mathematical claims, refining hypotheses, providing feedback on research methodology and experiments, implementing methods, and interpreting results.
We have not used generative AI tools for generating synthetic data sets, providing critical ingredients for proving mathematical claims, cleaning and reformatting data sets, and supporting qualitative and thematic data analysis,
and assisting in the writing of proofs and assisting with translation are not applicable to this work.
Additionally, we used generative AI tools for
summarizing or analyzing existing literature, 
improving readability, identifying relevant literature, formatting references, and suggesting a structure for a research paper. We have reviewed all AI-assisted work. AI-generated code served only as a draft, and the authors rewrote the architecture and the code themselves. The authors reviewed all AI-drafted text sentence by sentence and revised it where needed, checked every reported number against their own experimental logs, and checked every claim about prior work against the cited paper. We take responsibility for the final content of this work, including text, claims or artifacts produced with the aid of generative AI.

\subsection*{Ethics statement}
This work trains neural PDE solvers on the publicly available simulations of the Well~\citep{ohana2025well}. It involves no human subjects or personal data, and we see no ethical concerns beyond those of scientific computing in general.

\subsection*{Reproducibility statement}
The architectures, their widths and parameter counts are given in Appendix~\ref{app:architecture}, the two training procedures in Table~\ref{tab:recipe}, the transfer operators between levels in Appendix~\ref{app:transfer}, the scale normalization with its references and constants in Section~\ref{sec:scale}, and the adaptive rollout's indicator and balance rules in Section~\ref{sec:adaptive}, its thresholds in Table~\ref{tab:adaptive}. The dataset is the Well's compressible Euler set with its published normalization statistics, and the whole-frame baselines are trained through the public Flowers repository under the settings of Table~\ref{tab:recipe}. Every run's configuration is stated in the appendix tables, with the seed where the trainer takes one, and the seed comparison of Appendix~\ref{app:seeds} gives the spread a reader should expect. The code is available at \url{https://github.com/ChristopherSven/PARA}.


\subsubsection*{Acknowledgments}
Christopher Sven Olsson is supported by the Hong Kong PhD Fellowship Scheme (HKPFS) of the Research Grants Council of Hong Kong, reference number PF22-79256.

\bibliography{iclr2027_conference}
\bibliographystyle{iclr2027_conference}

\appendix
\section{Appendix}

\subsection{Notation}
\label{app:notation}
\begin{table}[H]
\caption{Notation.}
\label{tab:notation}
\small
\begin{center}
\begin{tabular}{lll}
\toprule
Symbol & Meaning & Shape \\
\midrule
$D$ & domain size in cells along each axis & 512 \\
$C$ & Number of fields & 4\\
$P$ & patch size in cells & 32\\
$H$ & halo width in cells & 16\\
$L$ & number of resolution levels & 4 \\
$B$ & batch size, patches processed concurrently &64 \\
$N$ & normalization, physical to normalized units & \\
$N^{-1}$ & inverse normalization, normalized to physical units & \\
$f_\theta$ & network, maps a stencil to a residual & \\
patch & unit of state at one level & $(C, P, P)$\\
stencil, $S$ & patch with its halo & $(C, P+2H, P+2H)$\\
\bottomrule   
\end{tabular}
\end{center}
\end{table}

\subsection{Method Details}

\subsubsection{Compressible Euler Equations}
\label{app:euler}

The Well's compressible Euler dataset solves the two-dimensional Euler
equations for a compressible gas in conservative form,
\begin{equation}
U_t + F(U)_x + G(U)_y = 0,
\end{equation}
\begin{equation}
U = \begin{bmatrix} \rho \\ \rho u \\ \rho v \\ e \end{bmatrix}, \quad
F(U) = \begin{bmatrix} \rho u \\ \rho u^2 + p \\ \rho u v \\ u(e+p) \end{bmatrix}, \quad
G(U) = \begin{bmatrix} \rho v \\ \rho u v \\ \rho v^2 + p \\ v(e+p) \end{bmatrix},
\end{equation}
closed by the ideal gas law
\begin{equation}
e = \frac{p}{\gamma - 1} + \frac{\rho (u^2 + v^2)}{2},
\end{equation}
with $U$ the vector of conserved fields, the mass density $\rho$, the
momentum densities $\rho u$ and $\rho v$ along $x$ and $y$, the
total energy density $e$, and $F(U)$ and $G(U)$ the fluxes along $x$
and $y$. Here $u$ and $v$ are the velocity components,
$p$ the pressure and $\gamma$ the ratio of specific heats.
The system is hyperbolic with largest signal speed $|u| + c$ along each axis,
where $c = \sqrt{\gamma p / \rho}$ is the sound speed.

\subsubsection{Scale normalization}
\label{app:scale}

The source-free compressible Euler equations, closed by the ideal-gas equation of state with fixed dimensionless $\gamma$, contain no dimensional constants and admit a three-parameter scaling symmetry~\citep{ibragimov_2023}, which is the basis of the scale normalization of Section~\ref{sec:scale}. Independent dilations of length, time and density induce dilations of velocity, momentum and energy that preserve the equations. The equations therefore prescribe no intrinsic length, time or density scale, and the scales of a problem come from its geometry and its initial and boundary data. This is what allows the constants of the normalization to be taken from each stencil.

Let $\bar{\rho} > 0$ and $\bar{E} > 0$ be the stencil means of density and total energy density, and $L_s$ the stencil side length, with $L_s / \Delta x = P + 2H$ fixed across levels. The reference density, velocity and time are
\[
\rho_{\mathrm{ref}} = \bar{\rho}, \qquad
U_E = \sqrt{\frac{\bar{E}}{\bar{\rho}}}, \qquad
T_E = \frac{L_s}{U_E}.
\]
The input fields in these units are
\[
\widehat{\rho} = \frac{\rho}{\bar{\rho}}, \qquad
\widehat{\mathbf{m}} = \frac{\mathbf{m}}{\bar{\rho}\,U_E}, \qquad
\widehat{E} = \frac{E}{\bar{\rho}\,U_E^2} = \frac{E}{\bar{E}},
\]
and the normalized density and energy have stencil mean one. The momentum scale is tied to the density and energy scales so that the ideal-gas pressure relation keeps its form,
\[
\widehat{p} = (\gamma - 1)\left(\widehat{E} -
\frac{|\widehat{\mathbf{m}}|^2}{2\widehat{\rho}}\right), \qquad
\widehat{p} = \frac{p}{\bar{\rho}\,U_E^2}.
\]
With lengths in units of $L_s$ and time in units of $T_E$, the Euler equations keep their original form, and the time step becomes
\[
\tau = \frac{\Delta t}{T_E} = \frac{U_E\,\Delta t}{L_s}.
\]
For a fixed stencil geometry and a dimensionally consistent numerical scheme, the normalized one-step update is therefore a function of the normalized fields and $\tau$~\citep{buckingham1914, barenblatt1996}. $\tau$ is supplied as a conditioning channel constant over the stencil, five input channels in two dimensions. It gives the update interval relative to the local reference time and carries the dependence on grid spacing and time step.

Taking $U_E$ from the state keeps the field normalization independent of $\Delta x$ and $\Delta t$. A velocity reference $\Delta x / \Delta t$ would change the normalized amplitudes whenever that ratio changes between levels. At fixed $\Delta t$, doubling $\Delta x$ halves the normalized momentum and quarters the normalized energy of an unchanged state. Our choice places this dependence in $\tau$ and leaves the normalized fields unchanged across levels.

The representation is invariant under the Euler scaling
\[
\mathbf{x}' = \lambda \mathbf{x}, \qquad t' = \mu t, \qquad
\rho' = \nu \rho, \qquad
\mathbf{m}' = \nu \frac{\lambda}{\mu}\,\mathbf{m}, \qquad
E' = \nu \left(\frac{\lambda}{\mu}\right)^2 E,
\]
for positive $\lambda$, $\mu$, $\nu$, with $L_s' = \lambda L_s$ and $\Delta t' = \mu \Delta t$. Under it $U_E' = (\lambda / \mu)\, U_E$, so the normalized fields and $\tau$ are unchanged, and scale-related stencils have identical network inputs. The predicted normalized residual is returned to physical units by the input stencil's constants $\bar{\rho}$, $\bar{\rho}\,U_E$ and $\bar{\rho}\,U_E^2$.

\subsubsection{Restriction and prolongation}
\label{app:transfer}
Two operators move values between adjacent levels of the MultiGrid (Section~\ref{sec:multigrid}).

\paragraph{Restriction.} A $2\times 2$ mean pool is applied over the whole finer grid. Cells in the one level coarser grid are marked if the finer grid has real values at their position. Masked coarse cells then take the mean of its four children values. The coarser levels of a MultiGrid are the exact restrictions of the finest, so the conserved quantities agree across levels.

\paragraph{Prolongation.}
Each coarse cell is subdivided into four equal children using a conservative, limited linear reconstruction, applied componentwise to the conserved variables. For a coarse-cell average \(u_{i,j}\), define the limited differences

$$
\begin{aligned}
\sigma^x_{i,j}
&=\operatorname{minmod}
\left(u_{i+1,j}-u_{i,j},\,u_{i,j}-u_{i-1,j}\right),\\
\sigma^y_{i,j}
&=\operatorname{minmod}
\left(u_{i,j+1}-u_{i,j},\,u_{i,j}-u_{i,j-1}\right).
\end{aligned}
$$

The minmod function returns the argument of smaller magnitude when both arguments have the same sign, and zero otherwise~\citep{leveque2002}. Neighbor indices are periodic at the domain boundaries. Averaging the linear reconstruction over each child gives

$$
u_{i,j}^{a,b}
=
u_{i,j}
+\frac{a}{4}\sigma^x_{i,j}
+\frac{b}{4}\sigma^y_{i,j},
\qquad a,b\in\{-1,+1\},
$$

where \(a\) and \(b\) identify the child’s position relative to the parent center. The factors of \(1/4\) correspond to the displacement of each child center by one quarter of the coarse-cell width along each axis.

The child averages satisfy

$$
\frac14\sum_{a,b\in\{-1,+1\}}u_{i,j}^{a,b}=u_{i,j},
$$

so prolongation preserves the integral of each conserved variable over the parent cell. Each child value also lies within the range of the parent and its four face-adjacent coarse neighbors, preventing interpolation overshoots beyond this local range.
Since \(\operatorname{minmod}(ca,cb)=c\,\operatorname{minmod}(a,b)\) for \(c>0\), prolongation commutes with positive componentwise rescaling of the conserved variables.

\subsection{Experiment Setup}
\label{app:experiment}
\subsubsection{Data}
\label{app:data}
We use the Well's compressible Euler dataset~\citep{ohana2025well}\footnote{\tiny \url{https://polymathic-ai.org/the_well/datasets/euler_multi_quadrants_periodicBC/}} which provides the numerical solution of the two-dimensional compressible Euler equations (Appendix~\ref{app:euler}) for mass density, two momentum densities and total energy density, closed by an ideal gas law with ratio of specific heats $\gamma$, together with per-field mean and standard deviation over its training split used for the data z-score normalization in Section~\ref{sec:objective}. The initial condition is a Riemann problem with piecewise constant states in quadrants on a periodic domain, whose interfaces launch shocks, contacts and rarefactions.

The full dataset spans ten values of $\gamma$. Its $\gamma = 1.4$ subset holds 400, 50 and 50 trajectories for training, validation and testing. Each trajectory has 101 frames, the initial condition and 100 steps of $\Delta t = 0.015\,\mathrm{s}$, a horizon of $1.5\,\mathrm{s}$. A frame holds the four conserved fields, the density $\rho$, the two components of the momentum $\mathbf{m}$ and the energy $E$, and the primitive pressure $p$, on a uniform $512 \times 512$ grid over a square domain of side $1\,\mathrm{m}$.

We use the $\gamma = 1.4$ subset to decouple solving from system identification, since a network trained on all ten values must identify $\gamma$ from the frame as well as advance the state. One frame in and one frame out gives 100 pairs per trajectory, 40,000 for training and 5,000 for test. PARA uses the four conserved fields and recovers $p$ through the ideal gas law, while the whole-frame networks use all five.

\begin{figure}[H]
\begin{center}
\includegraphics[width=\linewidth]{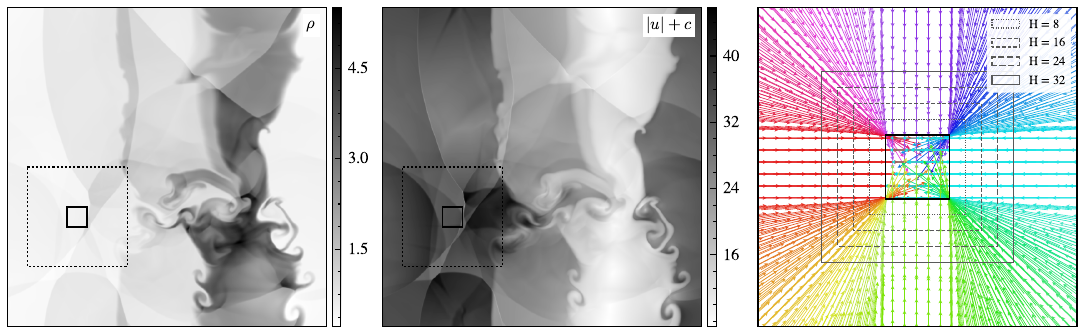}\\[2pt]
\includegraphics[width=\linewidth]{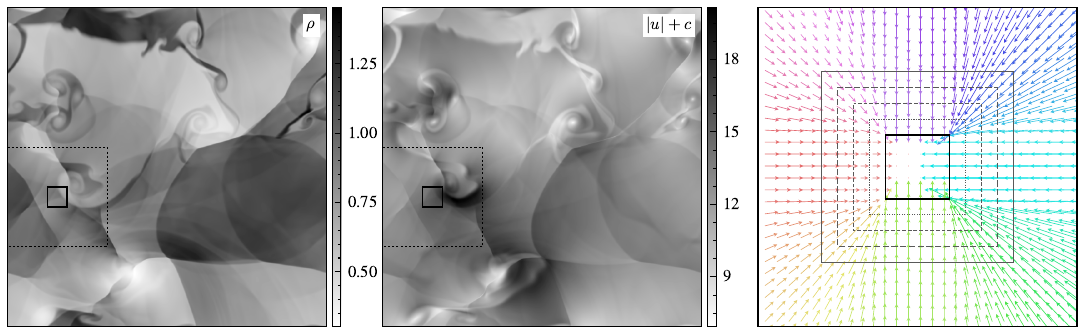}
\end{center}
\caption{The dependence map of two patches. The top and bottom rows are the training frames and patches with the most and the median number of cells outside the $H = 16$ stencil reaching the patch in one step, the patch in black. Left, the density $\rho$. Middle, the signal speed $|u| + c$ in cells per step. Right, the 160 cells around the patch, the dashed square on the left two panels, with the travel of every cell toward the patch in one step. An arrow that reaches the patch marks a cell whose state the patch depends on at the next step. Gray squares are the stencil outlines for $H = 8$, $16$, $24$ and $32$.}
\label{fig:dependence_map}
\end{figure}

\paragraph{Dependence map.}\label{app:dependence}
Figure~\ref{fig:dependence_map} shows the dependence map of a patch, the one-step travel of information from every cell of the training frame toward the patch, beside the density and the signal speed field of that frame. For a cell $x$, let $d(x)$ be the distance in cells to the nearest cell of the patch, the short way round the periodic domain, and $n(x)$ the unit vector along it. The distance information travels from $x$ in one step is $(u(x) \cdot n(x) + c(x))\,\Delta t / \Delta x$, the fastest characteristic speed toward the patch times the time step, in cells, with $c$ the sound speed and $\Delta x$ the cell size. A cell is in the domain of dependence of the patch when its arrow reaches the patch, that is when its travel is at least $d(x)$. The reach $(|u| + c)\,\Delta t / \Delta x$ bounds this travel in every direction. Over the training split it has a median of 12.1 cells and a 90th percentile of 17.9 (Table~\ref{tab:reach}), so a halo of 16 cells holds the reach of most cells.

\begin{figure}[H]
\centering
\begin{minipage}[t]{0.49\linewidth}
\centering
\includegraphics[width=\linewidth]{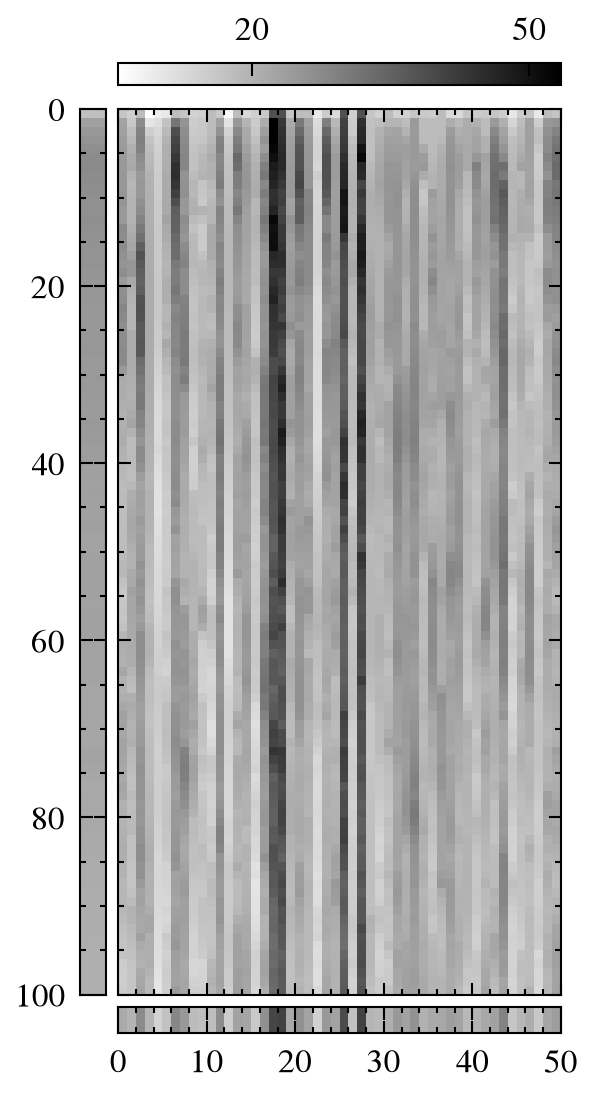}
\end{minipage}\hfill
\begin{minipage}[t]{0.49\linewidth}
\centering
\includegraphics[width=\linewidth]{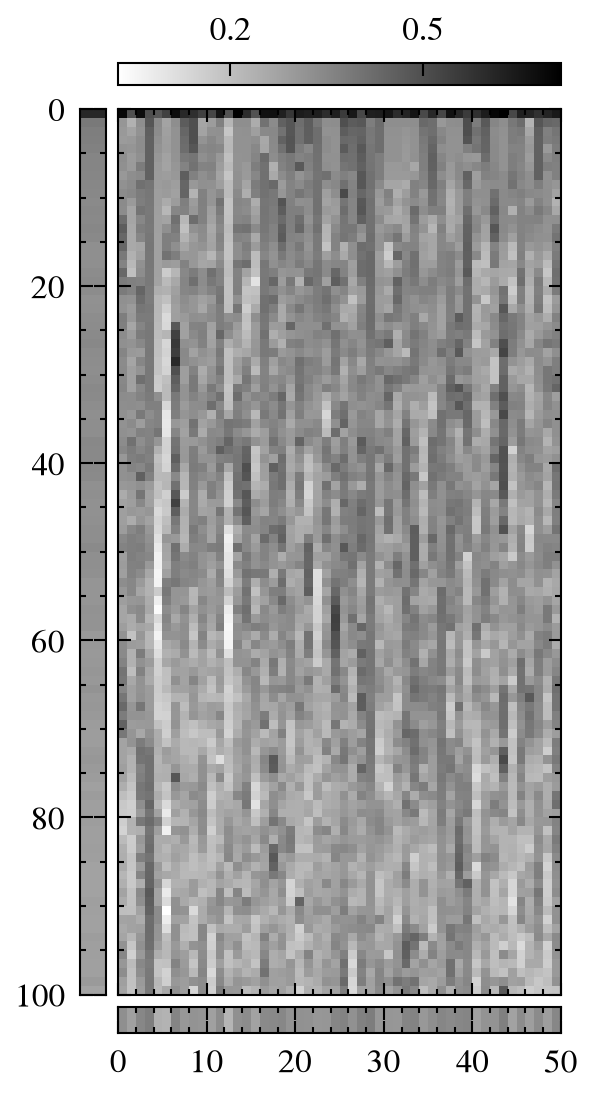}
\end{minipage}
\caption{\textbf{Signal reach and density step of every test frame.} Each column is a test trajectory and each row a frame. Left, the largest signal reach in the frame, the maximum over cells of $(|u| + c)\,\Delta t / \Delta x$ in cells. Right, the sharpest density step, the largest difference between neighboring cells divided by the frame's largest density. In the reach map on the left, trajectories 17, 27, 25, 18 and 6 carry the fastest signals, with maxima of 55.5, 53.1, 49.2, 47.3 and 42.5 cells a step, surpassing the halo width $H = 16$. In the density step map on the right, the largest steps all occur at the first frame, with maxima of 0.963, 0.963, 0.913, 0.908 and 0.864 of the peak density on trajectories 13, 43, 42, 0 and 2, and fade to about 0.3 within a few frames.}
\label{fig:error_follows}
\end{figure}

\paragraph{Signal reach.}\label{app:reach} Table~\ref{tab:reach} gives the distribution of the one-step signal reach over the training split, and Figure~\ref{fig:error_follows} its largest value in every test frame together with the sharpest density step.

\begin{table}[H]
\centering
\caption{\textbf{One-step signal reach over the training split.} For every cell of the 40,000 training frames, the distance its signal travels in one step, $(|u| + c)\,\Delta t / \Delta x$ cells, with $u$ the velocity, $c$ the sound speed at $\gamma = 1.4$, $\Delta t = 0.015$ and $\Delta x = 1/512$. Percentiles are read from a histogram with bins of 0.01 cells. The reach is a per-cell bound that ignores direction, which the dependence map of Figure~\ref{fig:dependence_map} accounts for.}
\label{tab:reach}
\begin{tabular}{lr}
\toprule
Percentile & Reach (cells) \\
\midrule
50 & 12.05 \\
90 & 17.93 \\
99 & 28.77 \\
99.9 & 35.53 \\
99.99 & 41.94 \\
maximum & 65.22 \\
\bottomrule
\end{tabular}
\end{table}

\subsubsection{Training procedure}
\label{app:training_procedure}
Table~\ref{tab:recipe} gives the training procedures of the whole-frame and PARA training procedures. The whole-frame schedule warms up linearly over 5 epochs and then decays by cosine to a tenth of the peak rate, while the PARA schedule decays by cosine to zero. Three exceptions apply to scOT. The whole-frame scOT uses a learning rate of $5 \times 10^{-4}$ and trains in float32 rather than float16 with a loss scaler, and the PARA scOT trains at a batch of 512 stencils. Both losses are the mean square error in normalized units. The whole-frame checkpoint is the best validation VRMSE over 80 frames and the PARA checkpoint the best validation MSE over 248 pairs. Each of the 40,000 frame pairs yields 340 stencils, and the PARA conditioning is four level channels under statistical normalization and one channel of $\tau$ under scale normalization.

\begin{table}[H]
\centering
\small
\caption{\textbf{Training procedures of the two forms.} The top block is shared, the middle block is each form's training procedure, and the bottom block is what each form requires.}
\label{tab:recipe}
\begin{tabular}{lcc}
\toprule
Setting & Whole frame & PARA \\
\midrule
epochs & 40 & 40 \\
loss & MSE & MSE \\
GPU & RTX 4090 & RTX 4090 \\
\midrule
optimizer & AdamW & Adam \\
learning rate & $10^{-3}$ & $3 \times 10^{-4}$ \\
schedule & warmup, cosine & cosine \\
weight decay & $10^{-2}$ & 0 \\
precision & float16 & bfloat16 \\
checkpoint & validation VRMSE & validation MSE \\
\midrule
sample & frame pair & stencil pair \\
samples per epoch & 40,000 & 13.6\,M \\
batch & 4 frames & 64 stencils \\
channels in, out & 5, 5 & 4 + conditioning, 4 \\
target & next frame & patch residual \\
\bottomrule
\end{tabular}
\end{table}

Over forty epochs, the whole-frame U-Net takes 400 thousand gradient steps at a batch of 4 frames and trains in 32 hours, and the PARA U-Net takes 8.5 million steps at a batch of 64 stencils and trains in 85 hours (Table~\ref{tab:WholeVsPARA_detail}). The ten-epoch PARA U-Net of Table~\ref{tab:H_ablation} trains in 21 hours.

\begin{table}[H]
\centering
\caption{\textbf{Training cost at 40 epochs over the 40,000 training pairs behind Table~\ref{tab:1stepVRMSE}.} Whole frame trains through the Flowers repository at batch 4 frames, 10,000 steps per epoch. PARA trains at batch 64 stencils, 212,500 steps per epoch, since one pair yields 340 stencils over the four levels. The PARA scOT ($\dagger$) trains at batch 512 and eager as it is launch bound at batch 64. Step is the wall clock between consecutive gradient steps of the same epoch, validation excluded. Wall time includes the validation pass of every epoch. The whole-frame rows train eager, the scOT with mixed precision off ($\ddagger$) and the other three under Flowers' float16. PARA trains under bfloat16 with the network compiled, the scOT excepted. All runs on one RTX 4090 NVIDIA card.}
\label{tab:WholeVsPARA_detail}
\begin{tabular}{lcccc}
\toprule
model & parameters & wall time (h) & step (ms) & steps\\
\midrule
\multicolumn{5}{l}{\emph{Whole Frame}} \\
CNextU-Net & 18,571,565 & 15.4 & 137.1 & 400,000\\
Flower & 17,336,565 & 24.0 & 214.7 & 400,000\\
scOT $\ddagger$ & 17,706,166 & 24.3 & 217.8 & 400,000\\
U-Net & 17,518,661 & 31.9 & 284.7 & 400,000\\
\midrule
\multicolumn{5}{l}{\emph{PARA}} \\
CNextU-Net & 18,572,320 & 70.1 & 29.6 & 8,500,000\\
U-Net & 17,521,156 & 85.1 & 35.9 & 8,500,000\\
Flower & 17,329,684 & 85.5 & 36.1 & 8,500,000\\
scOT $\dagger$ & 17,706,964 & 90.7 & 302.8 & 1,075,000\\
\bottomrule
\end{tabular}
\end{table}

\begin{figure}[H]
\centering
\begin{minipage}[t]{0.48\linewidth}
\centering
\includegraphics[width=\linewidth]{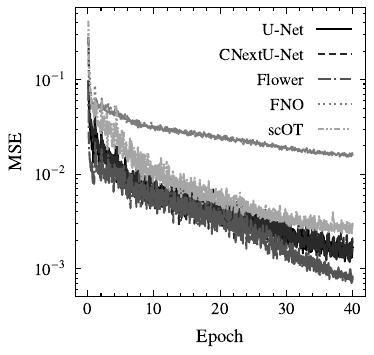}
\end{minipage}\hfill
\begin{minipage}[t]{0.48\linewidth}
\centering
\includegraphics[width=\linewidth]{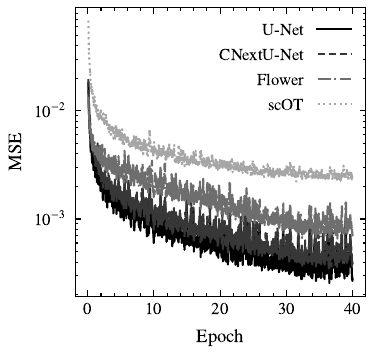}
\end{minipage}
\caption{\textbf{Training loss of the forty-epoch runs of
Table~\ref{tab:1stepVRMSE}.} Left, whole frame, the mean square error of the statistically normalized next frame. Right, PARA, the mean square error of the statistically normalized change of the patch. Each curve is the training loss averaged
over a tenth of an epoch, on a log axis against the epoch. Curves
compare within a panel and not across, since the two panels measure
different quantities in different units, and an epoch is 10,000
gradient steps on the left and 212,500 on the right, 26,875 for the
PARA scOT at batch 512.}
\label{fig:loss}
\end{figure}

\begin{figure}[H]
\centering
\includegraphics[width=0.5\linewidth]{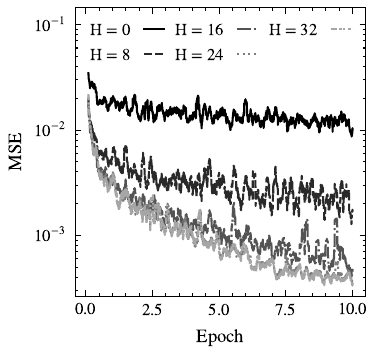}
\caption{\textbf{Training loss of the halo width ablation.} The
ten-epoch PARA U-Net at $H = 0$, $8$, $16$, $24$ and $32$, the mean square error of the statistically normalized change of the patch, averaged over a
tenth of an epoch, on a log axis against the epoch. The runs at
$H = 24$ and $32$ train without level 1, whose 64 cells are narrower than their stencil, so their loss is over 336 stencils per pair against 340.
Without a halo the loss stops falling within the first epoch, at
$H = 8$ it falls to a fifth of that, and from $H = 16$ the three
curves lie on top of each other, the same saturation as the VRMSE of
Table~\ref{tab:H_ablation}.}
\label{fig:loss_halo}
\end{figure}

\begin{figure}[H]
\centering
\includegraphics[width=0.5\linewidth]{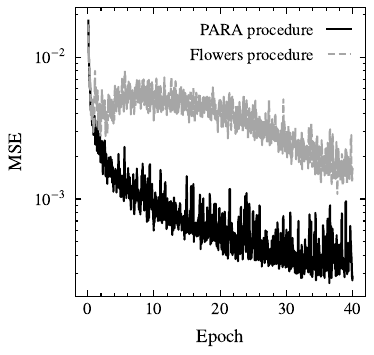}
\caption{\textbf{Training loss of the PARA U-Net under the two
procedures.} The same network and stencils, $P = 32$, $H = 16$, forty
epochs, the mean square error of the statistically normalized change of the patch,
averaged over a tenth of an epoch, on a log axis against the epoch.
Under the whole-frame procedure the loss climbs through the five epochs of
warmup as the rate rises to $10^{-3}$ and falls from there, ending
about five times above the PARA procedure's, the gap of
Table~\ref{tab:recipe_control}.}
\label{fig:loss_2_recipes}
\end{figure}

\subsubsection{Evaluations}
We report the variance-scaled root mean squared error
(VRMSE)~\citep{ohana2025well}, which normalizes the error of each field by
the variance of its ground truth. This makes errors comparable across
fields of different magnitude, such as density and energy. For a
predicted field $v$ and ground truth $u$,
\begin{equation}
\text{VRMSE}(u,v) =
\left( \frac{\langle |u-v|^2 \rangle}
            {\langle |u-\bar{u}|^2 \rangle + \epsilon} \right)^{1/2},
\end{equation}
where $\langle\cdot\rangle$ denotes the mean over the spatial domain,
$\bar{u}$ is the spatial mean of $u$, and $\epsilon = 10^{-7}$ prevents
division by zero when the ground truth is spatially constant.

Every frame of the test set is predicted one step from the ground-truth
frame before it, 5000 pairs. The ground truth becomes a TreeGrid with
every patch at one level $l$, the network advances it, and the
prediction is the finest level of the completed tree, so every level is
scored on the same $512^2$ grid. We score the Well's five fields, density, the two momenta, energy and pressure, with the Well's implementation, and report the mean over fields and pairs. The whole-frame networks predict the pressure directly, while PARA recovers it from its four predicted conserved fields through the ideal gas law.

\subsection{Architecture}
\label{app:architecture}
We use four backbones, the U-Net~\citep{ronneberger2015unet}, CNextU-Net~\citep{ohana2025well}, Flower~\citep{muser2026flowers}, the best published whole-frame model on it, and scOT~\citep{herde2024poseidon}. We do not use AMR-Transformer~\citep{xu2025amrtransformer}.\footnote{Its Shockwave results are on an unreleased $128^2$ dataset from an unnamed solver, and the released code uses only the velocity-gradient criterion of the paper's four, so neither its numbers nor its method can be reproduced. Its Figure 1 gains involve no learned component. They compare an adaptive partition of a $1024^2$ field against a regular $512^2$ grid, both scored against the field itself, and a quadtree of block means alone reproduces the trade-off.}

A network is run in one of two configurations. Whole-frame, it takes the five fields on the $512^2$ frame and predicts the next frame. In PARA, it takes the four conserved fields on the $64^2$ stencil, $P=32$ and $H=16$, with $L=4$ one-hot level channels and predicts the residual of stencil. Which networks run in which configuration is stated with each result. Training details are in Appendix~\ref{app:training_procedure}.

\subsubsection{U-Net}

The U-Net~\citep{ronneberger2015unet} is an encoder-decoder architecture with a bottleneck at the coarsest resolution, and each encoder stage above it connected by a skip connection to the decoder stage at the same resolution. Our U-Net spans four resolutions. Each of our encoder and decoder stages is composed of a block of two zero-padded $3\times 3$ convolutions, each followed by group normalization with two groups~\citep{wu2018groupnorm} and a Gaussian error linear unit (GELU)~\citep{hendrycks2016gelu}. The first encoder stage lifts the input channels to $W = 96$. Each later encoder stage halves the resolution by $2\times 2$ max pooling and doubles the channels. Each decoder stage doubles the resolution by bilinear upsampling, concatenates the encoder output at that resolution, and halves the channels. A final $1\times 1$ convolution with no activation maps the $W = 96$ channels to the output fields.

Table~\ref{tab:UNet} gives the whole-frame and PARA forms. The whole-frame U-Net takes the five fields, $\rho$, $\mathbf{m}$, $E$ and $p$, on the $512^2$ frame and returns the five fields on the next frame. The PARA U-Net takes the four conserved fields, $\rho$, $\mathbf{m}$ and $E$, on the stencil with the conditioning channels appended, four one-hot level channels under statistical normalization or one channel of $\tau$ under scale normalization, and returns the residual of the four fields on the stencil, of which the patch is kept. The two networks differ only in the first and last convolutions, which is the small gap in their parameter counts.

\begin{table}[h]
\centering
\caption{The U-Net in its whole-frame and PARA forms. Every stage is two rounds of a zero-padded $3\times 3$ convolution, group normalization and GELU. The two differ only in the input and output channels and in the resolutions the four stages span. The PARA column is shown for $P = 32$ and $H = 16$ under statistical normalization, whose input is $(5, 64, 64)$ under scale normalization.}
\label{tab:UNet}
\begin{tabular}{lcc}
\toprule
Hyperparameter & whole frame & PARA\\
\midrule
input & $(5, 512, 512)$ & $(8, 64, 64)$\\
output & $(5, 512, 512)$ & $(4, 64, 64)$\\ 
resolutions & $512^2$, $256^2$, $128^2$, $64^2$ & $64^2$, $32^2$, $16^2$, $8^2$ \\
channels    & 96, 192, 384, 768 & 96, 192, 384, 768 \\
parameters & 17,518,661 & 17,521,156 \\
\bottomrule
\end{tabular}
\end{table}

\subsubsection{CNextU-Net}

The CNextU-Net~\citep{ohana2025well} is the U-Net shape with
ConvNeXt blocks~\citep{liu2022convnet} in place of the convolution
pairs. A block is a depthwise $7 \times 7$ convolution, layer
normalization~\citep {ba2016layernormalization} over the channels, a linear layer expanding the channels
fourfold, GELU, a linear layer back, a learned per-channel scale
initialized at $10^{-6}$, and a residual addition. A $3 \times 3$
convolution lifts the input channels to $W = 42$. The encoder has four
stages of two blocks, each stage ending in a normalization and a
$2 \times 2$ stride-2 convolution that halves the resolution and
doubles the channels. One block sits at the neck. The decoder mirrors
the encoder, each stage beginning with a normalization and a
$2 \times 2$ stride-2 transposed convolution that doubles the
resolution and halves the channels, the encoder output at that
resolution concatenated and reduced by a $1 \times 1$ convolution
before its two blocks. A final $3 \times 3$ convolution maps the
$W = 42$ channels to the output fields. Our stencil version is the
Flowers repository's port of the Well's model~\citep{muser2026flowers}
reduced to two dimensions, without conditioning, stochastic depth or
gradient checkpointing, and otherwise as published.

Table~\ref{tab:CNextUNet} gives the whole-frame and PARA forms. The whole-frame CNextU-Net takes the five fields, $\rho$, $\mathbf{m}$, $E$ and $p$, on the $512^2$ frame and returns the five fields on the next frame. The PARA CNextU-Net takes the four conserved fields, $\rho$, $\mathbf{m}$ and $E$, on the stencil with the conditioning channels appended, four one-hot level channels under statistical normalization or one channel of $\tau$ under scale normalization, and returns the residual of the four fields on the stencil, of which the patch is kept. The two differ only in the first and last convolutions.

\begin{table}[h]
\centering
\caption{The CNextU-Net in its whole-frame and PARA forms. Every stage is two ConvNeXt blocks, one at the neck. The two differ only in the input and output channels and in the resolutions the stages span. The PARA column is shown for $P = 32$ and $H = 16$ under statistical normalization, whose input is $(5, 64, 64)$ under scale normalization.}
\label{tab:CNextUNet}
\begin{tabular}{lcc}
\toprule
Hyperparameter & whole frame & PARA \\
\midrule
input & $(5, 512, 512)$ & $(8, 64, 64)$ \\
output & $(5, 512, 512)$ & $(4, 64, 64)$ \\
resolutions & $512^2$, $256^2$, $128^2$, $64^2$, $32^2$ & $64^2$, $32^2$, $16^2$, $8^2$, $4^2$ \\
channels & 42, 84, 168, 336, 672 & 42, 84, 168, 336, 672 \\
parameters & 18,570,807 & 18,572,320 \\
\bottomrule
\end{tabular}
\end{table}

\subsubsection{Flower}
Flower~\citep{muser2026flowers} is a U-Net architecture whose blocks are built on a self-warp instead of a convolution. Its block is a self-warp, a $1 \times 1$ residual projection, group normalization with 40 groups and GELU. The self-warp predicts a displacement field per head from its input with two $1 \times 1$ convolutions, projects the input by a $1 \times 1$ convolution, and samples the projection at the displaced positions by bilinear interpolation, $u(x) \mapsto u(x + d(x))$, with $W / 4 = 40$ heads at $W = 160$. The receptive field is learned, not set by a kernel. Two coordinate channels are concatenated to the fields, and a $1 \times 1$ lift takes the result to $W$. The encoder has three levels of one block, each followed by a $2 \times 2$ stride-2 convolution and ReLU that halves the resolution and doubles the channels, then one block at the bottleneck. The decoder mirrors it, one block at the coarse resolution that reduces the channels to those of the encoder output at the next resolution, a $2 \times 2$ stride-2 transposed convolution and ReLU that doubles the resolution, then that encoder output concatenated, which doubles the channels. Two $1 \times 1$ convolutions with a ReLU between map the $2W$ channels to the output fields.

Table~\ref{tab:Flower} gives the whole-frame and PARA forms. The whole-frame Flower is the Flowers repository's model. Its warps wrap periodically, the dataset's boundary condition read at build time, and it is conditioned on $\gamma$ through feature-wise linear modulation, which the unconditioned run needed to train. The stencil version is our port reduced to two dimensions without conditioning or dropout, and with one change for the stencil, its warps do not wrap, a stencil's edge is the halo and not a periodic boundary, so samples beyond it read zero. The whole-frame Flower takes the five fields, $\rho$, $\mathbf{m}$, $E$ and $p$, on the $512^2$ frame and returns the five fields on the next frame. The PARA Flower takes the four conserved fields, $\rho$, $\mathbf{m}$ and $E$, on the stencil with the conditioning channels appended, four one-hot level channels under statistical normalization or one channel of $\tau$ under scale normalization, and returns the residual of the four fields on the stencil, of which the patch is kept. Both forms also take two coordinate channels.

\begin{table}[h]
\centering
\caption{Flower in its whole-frame and PARA forms. Every level is one block of a self-warp with 40 heads, group normalization and GELU. The PARA column is shown for $P = 32$ and $H = 16$ under statistical normalization, whose input is $(5 + 2, 64, 64)$ under scale normalization.}
\label{tab:Flower}
\begin{tabular}{lcc}
\toprule
Hyperparameter & whole frame & PARA \\
\midrule
input & $(5 + 2, 512, 512)$ & $(8 + 2, 64, 64)$ \\
output & $(5, 512, 512)$ & $(4, 64, 64)$ \\
resolutions & $512^2$, $256^2$, $128^2$, $64^2$ & $64^2$, $32^2$, $16^2$, $8^2$ \\
channels & 160, 320, 640, 1280 & 160, 320, 64 \\
heads & 40 & 40 \\
conditioning & $\gamma$, FiLM & none \\
parameters & 17,329,362 & 17,329,684 \\
\bottomrule
\end{tabular}
\end{table}

\subsubsection{scOT}

scOT~\citep{herde2024poseidon} is a Swin-v2 transformer~\citep{liu2022swintv2}
in a U-Net shape, taken from the Flowers repository, which shares one
definition between the whole-frame and stencil runs. A $4 \times 4$
stride-4 convolution embeds each $4 \times 4$ block of cells as one
token of width $W = 32$, followed by layer normalization. The encoder
has four stages of eight Swin-v2 layers, at widths $W$, $2W$, $4W$,
$8W$ and 2, 4, 8, 16 heads. Each layer is multi-head self-attention
within $7 \times 7$ windows of tokens, the windows shifted by three
tokens in every second layer, then a two-layer MLP of ratio four with
GELU, both with a residual and post normalization, and stochastic depth
rising linearly to 0.1. Position enters through Swin-v2's relative
position bias, there is no absolute position embedding. Between
stages a patch merging concatenates each $2 \times 2$ block of tokens
and maps it linearly to twice the width. The decoder mirrors the
encoder, a patch unmerging maps each token linearly to a $2 \times 2$
block at half the width, and the encoder's output at that resolution
is added, not concatenated, after one ConvNeXt block~\citep{liu2022convnet}
of a $7 \times 7$ depthwise convolution, layer normalization and an MLP of
ratio four. A $4 \times 4$ stride-4 transposed convolution recovers
the cells from the tokens and a $5 \times 5$ convolution mixes them.

Table~\ref{tab:scOT} gives the whole-frame and PARA forms. Both are the
yaml's setting, width 32, depths 8, 8, 8, 8, window 7, without
conditioning. A token grid that is not a multiple of the window is
padded with zero tokens, and a grid smaller than the window shrinks
the window to the grid with no shift, so the whole frame attends over
$7 \times 7$ windows at every stage, while the stencil's two coarsest
stages, $4 \times 4$ and $2 \times 2$ tokens, attend over the whole
grid. Neither version wraps at the frame's edge. The whole-frame scOT
trains in full precision, since under the whole-frame procedure's float16 mixed
precision its attention over $128 \times 128$ tokens overflows and
the loss scaler skips every step. The
stencil scOT trains at batch 512 in place of 64, since the network is
launch-bound at the stencil's 256 tokens and 64 would have taken 22
days. The whole-frame scOT takes the five fields, $\rho$, $\mathbf{m}$, $E$ and $p$, on the $512^2$ frame and returns the five fields on the next frame. The PARA scOT takes the four conserved fields, $\rho$, $\mathbf{m}$ and $E$, on the stencil with the conditioning channels appended, four one-hot level channels under statistical normalization or one channel of $\tau$ under scale normalization, and returns the residual of the four fields on the stencil, of which the patch is kept.

\begin{table}[h]
\centering
\caption{scOT in its whole-frame and PARA forms. Every stage is eight Swin-v2 layers with $7 \times 7$ windows, and the skips pass through one ConvNeXt block. The PARA column is shown for $P = 32$ and $H = 16$ under statistical normalization, whose input is $(5, 64, 64)$ under scale normalization.}
\label{tab:scOT}
\begin{tabular}{lcc}
\toprule
Hyperparameter & whole frame & PARA \\
\midrule
input & $(5, 512, 512)$ & $(8, 64, 64)$ \\
output & $(5, 512, 512)$ & $(4, 64, 64)$ \\
token grids & $128^2$, $64^2$, $32^2$, $16^2$ & $16^2$, $8^2$, $4^2$, $2^2$ \\
widths & 32, 64, 128, 256 & 32, 64, 128, 256\\
heads & 2, 4, 8, 16 & 2, 4, 8, 16 \\
window & 7 & 7, 7, 4, 2 \\
precision & float32 & bfloat16 \\
batch & 4 frames & 512 stencils \\
parameters & 17,706,166 & 17,706,964 \\
\bottomrule
\end{tabular}
\end{table}

\subsection{Additional results}

\subsubsection{One-step error distribution}
\label{app:vrmse_map}

\begin{figure}[H]
\centering
\begin{minipage}[t]{0.30\linewidth}
\centering
\includegraphics[width=\linewidth]{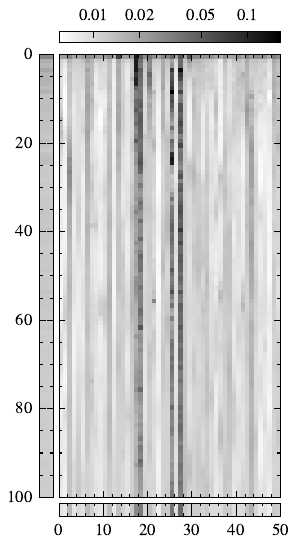}
\end{minipage}\hfill
\begin{minipage}[t]{0.30\linewidth}
\centering
\includegraphics[width=\linewidth]{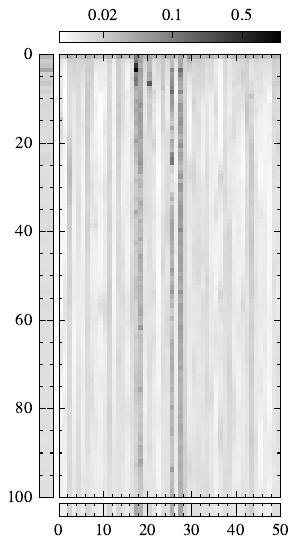}
\end{minipage}\\[4pt]
\begin{minipage}[t]{0.30\linewidth}
\centering
\includegraphics[width=\linewidth]{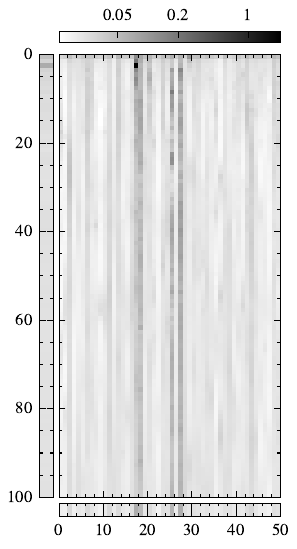}
\end{minipage}\hfill
\begin{minipage}[t]{0.30\linewidth}
\centering
\includegraphics[width=\linewidth]{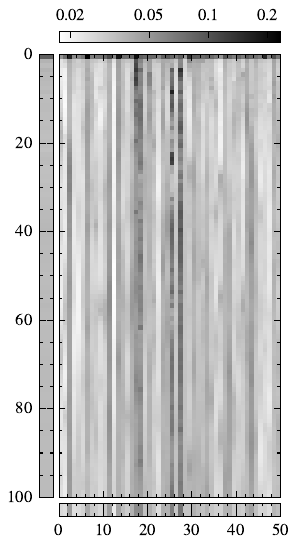}
\end{minipage}
\caption{\textbf{One-step VRMSE of every test pair for the four PARA backbones of Table~\ref{tab:1stepVRMSE}.} Top left U-Net, top right CNextU-Net, bottom left Flower, bottom right scOT. Each map holds the 50 test trajectories along the horizontal axis and their 100 frames down the vertical, one cell per pair, level 4, on a log color scale. Every prediction starts from the true frame, so the vertical axis is the frame index and not a rollout step. The strip below a map is the mean over frames per trajectory, the strip to its left the mean over trajectories per frame, on the map's color scale. Each map's color range is its own, from its smallest to its largest VRMSE.}
\label{fig:vrmse_map}
\end{figure}

\begin{figure}[H]
\centering
\includegraphics[width=\linewidth]{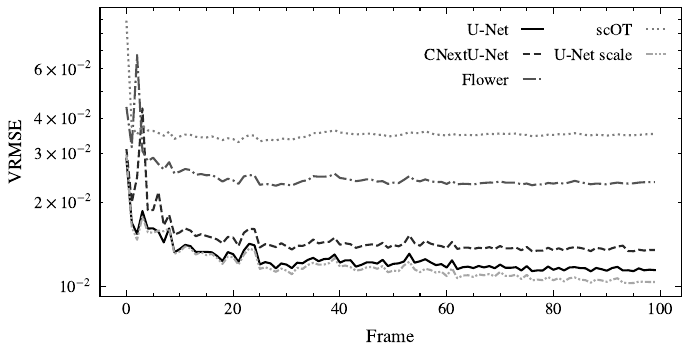}
\caption{\textbf{One-step VRMSE by frame index.} The mean over the 50
test trajectories of the level-4 VRMSE at each frame, for the four PARA
backbones of Table~\ref{tab:1stepVRMSE} under statistical normalization and the U-Net under the data-free scale normalization of Table~\ref{tab:scale}.
Every prediction starts from the true frame, so the horizontal axis is
the position in the trajectory and not a rollout step. Log scale.}
\label{fig:vrmse_frames}
\end{figure}

\subsubsection{Rollout}

\begin{table}[H]
\centering
\caption{\textbf{Rollout VRMSE, mean and median.} The medians of
Table~\ref{tab:rollout}, over the same 50 test trajectories and the frames of each range. A mean far above its median marks a few diverging trajectories, as for the PARA scOT over frames 1 to 20. The
published rows are medians over test trajectories on all ten $\gamma$
of one rollout from frame 17, run through both frame ranges without restart.}
\label{tab:rollout_median}
\small
\begin{tabular}{lrrrr}
\toprule
& \multicolumn{2}{c}{Whole frame} & \multicolumn{2}{c}{PARA} \\
\cmidrule(lr){2-3} \cmidrule(lr){4-5}
Backbone & mean & median & mean & median \\
\midrule
\multicolumn{5}{l}{\emph{Frames 1--20}} \\
U-Net      & 0.651 & 0.644 & 0.110 & 0.081 \\
CNextU-Net & 0.700 & 0.689 & 0.144 & 0.100 \\
Flower     & 0.207 & 0.181 & 0.169 & 0.151 \\
scOT       & 0.634 & 0.624 & 1.46  & 0.178 \\
\multicolumn{5}{l}{\emph{Published, all $\gamma$}} \\
Walrus, 6 frames~\citep{mccabe2026walrus}    & -- & 0.0720 & -- & -- \\
Poseidon-L, 1 frame~\citep{mccabe2026walrus} & -- & 0.0682 & -- & -- \\
\midrule
\multicolumn{5}{l}{\emph{Frames 21--60}} \\
U-Net      & 0.761 & 0.794 & 0.180 & 0.162 \\
CNextU-Net & 0.830 & 0.831 & 0.222 & 0.210 \\
Flower     & 0.320 & 0.311  & 0.297 & 0.290 \\
scOT       & 0.770 & 0.793 & 0.300 & 0.246 \\
\multicolumn{5}{l}{\emph{Published, all $\gamma$}} \\
Walrus, 6 frames~\citep{mccabe2026walrus}    & -- & 0.3408 & -- & -- \\
Poseidon-L, 1 frame~\citep{mccabe2026walrus} & -- & 0.2807 & -- & -- \\
\bottomrule
\end{tabular}
\end{table}

\subsubsection{Sensitivity maps}

\begin{figure}[H]
\begin{center}
\includegraphics[width=\linewidth]{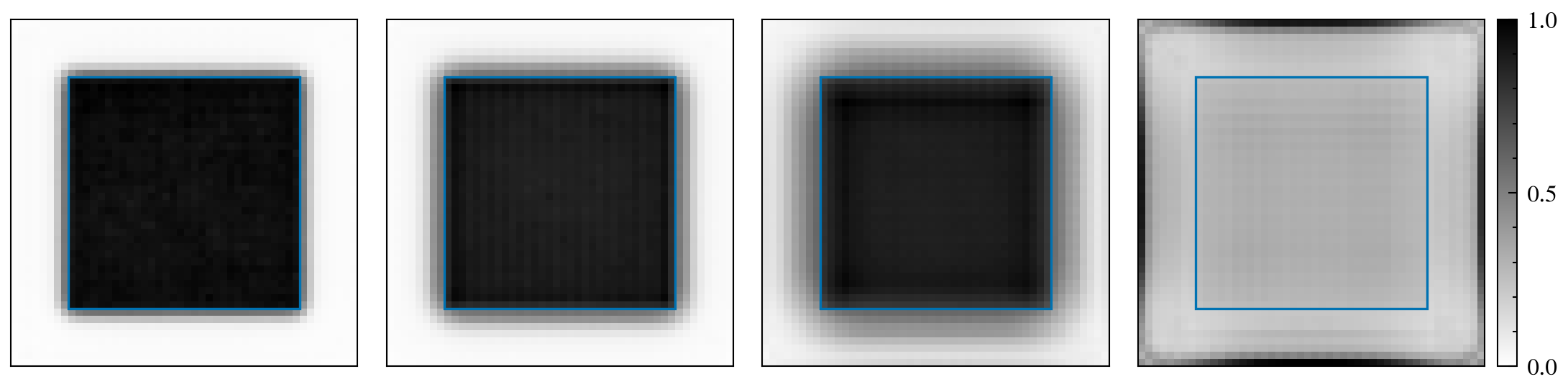}\\[2pt]
\includegraphics[width=\linewidth]{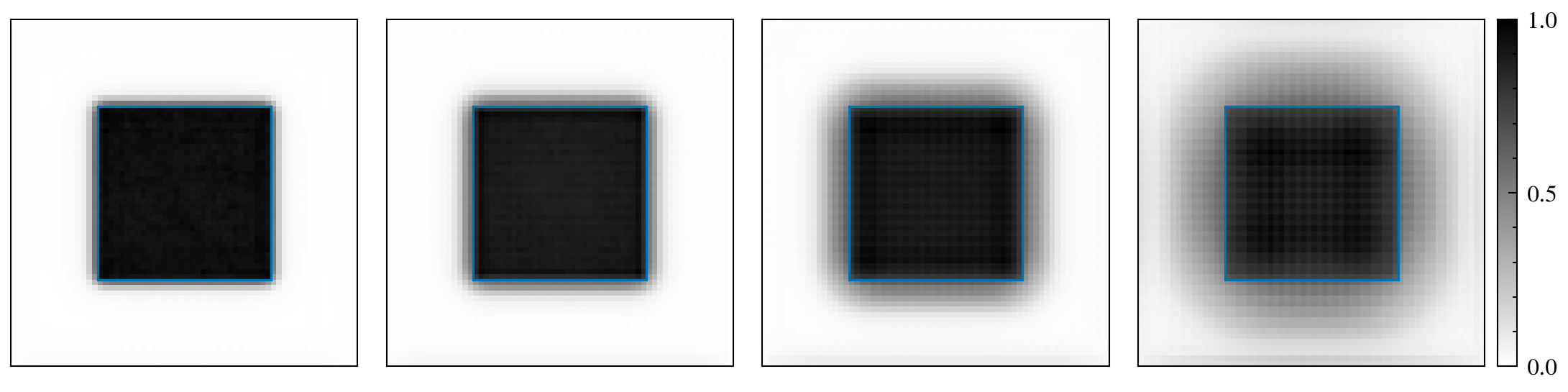}\\[2pt]
\includegraphics[width=\linewidth]{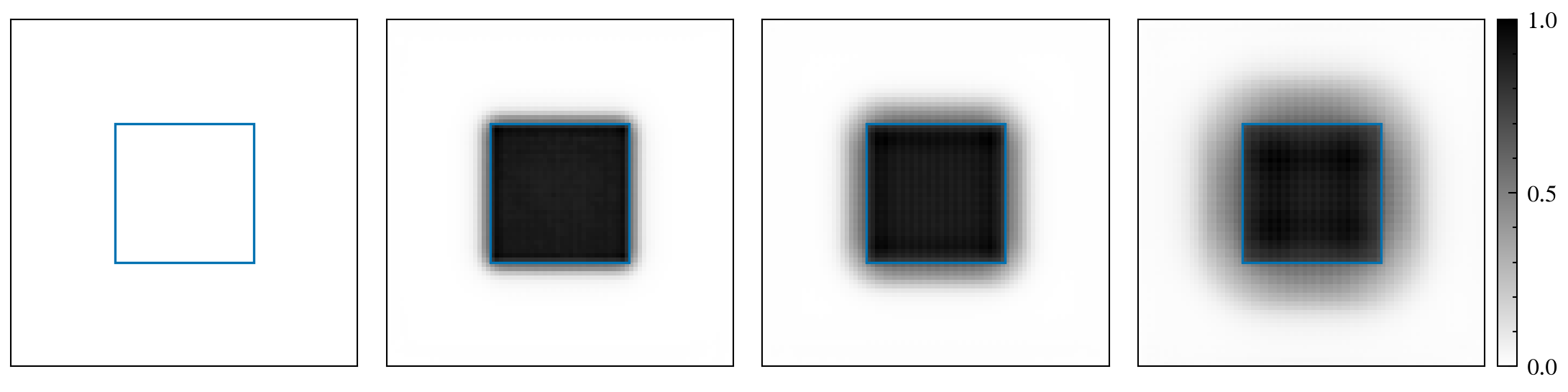}\\[2pt]
\includegraphics[width=\linewidth]{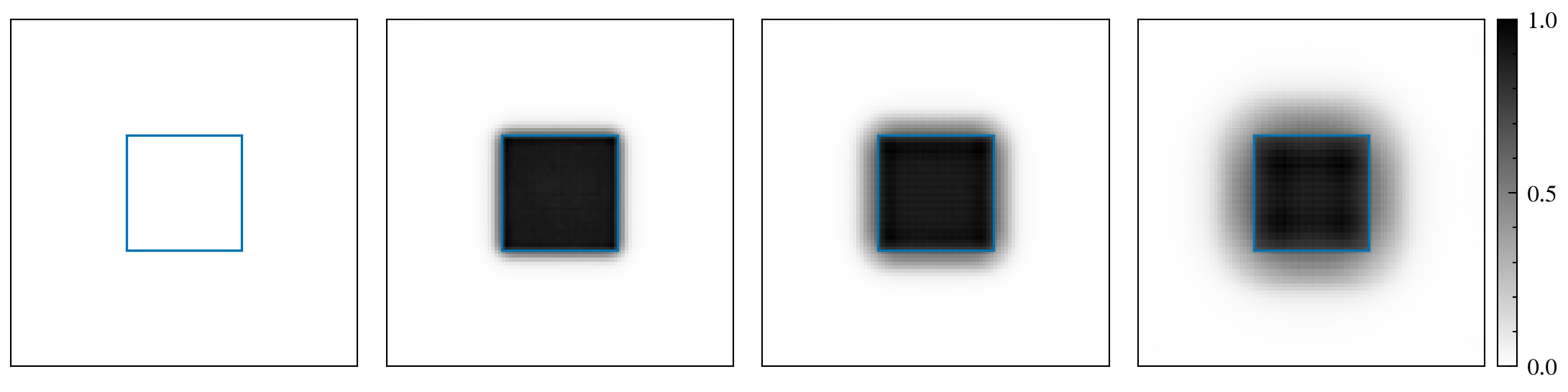}
\end{center}
\caption{\textbf{Sensitivity maps of the PARA U-Net} at ten epochs for the halo widths of Table~\ref{tab:H_ablation}, $H = 8$, $16$, $24$ and $32$ top to bottom, levels 1 to 4 left to right. Level 1 is absent for $H \geq 24$, where the stencil is wider than the level. Each map is the absolute gradient of the patch residual's $L_1$ norm with respect to each input cell, averaged over the four input fields and over every stencil of that level in 500 test frames, and divided by its own peak. The blue square marks the patch. Figure~\ref{fig:sensitivity_halo} averages the level-4 maps over square rings outward from the patch, with $r = 0$ the patch's own boundary ring.}
\label{fig:sensitivity_maps}
\end{figure}

Figure~\ref{fig:sensitivity_halo} shows how the trained network uses its halo, through the gradient of the patch residual with respect to each input cell, averaged over the ring of cells at each distance from the patch (Figure~\ref{fig:sensitivity_maps}). For $H \geq 16$ the sensitivity falls by an order of magnitude over 16 cells, and the curves coincide where they overlap, so the network weights a cell by its distance and not by its halo width. For $H = 8$, where 5 percent of patches are contained, the sensitivity is flat over the halo and rises toward its edge, so the network leans on the boundary of what it sees. Every curve rises at its halo edge, from a factor of two at $H = 8$ to a small tail at $H = 32$, a trace of the domain of dependence the stencil cuts off.

\label{app:sensitivity}

\subsubsection{Adaptive rollout}
\label{app:adaptive}

\begin{figure}[H]
\centering
\includegraphics[width=0.88\textwidth]{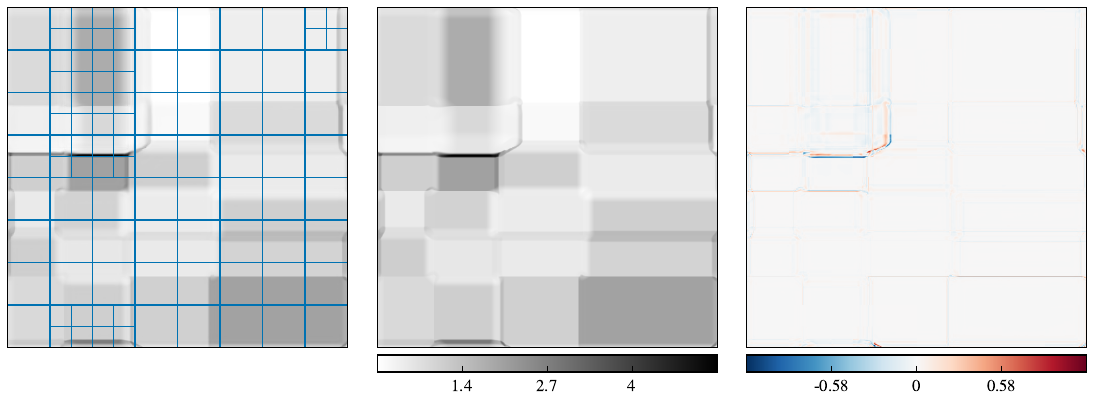}\\[2pt]
\includegraphics[width=0.88\textwidth]{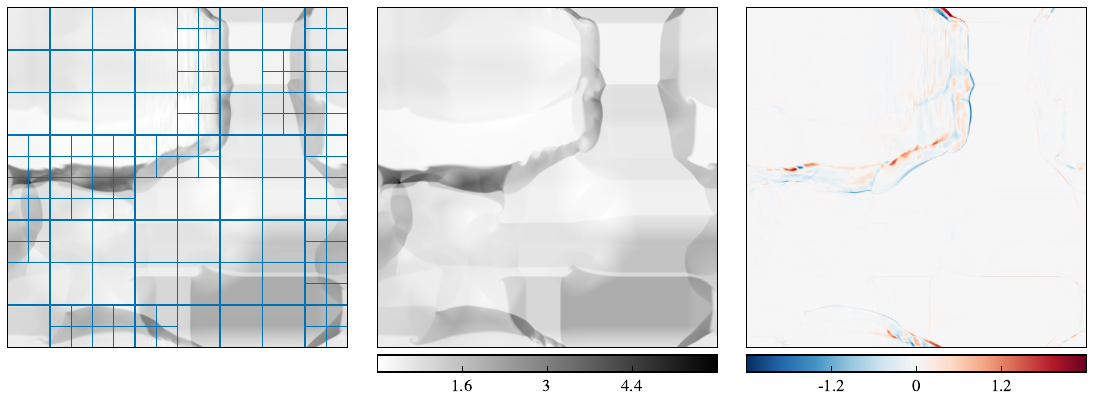}\\[2pt]
\includegraphics[width=0.88\textwidth]{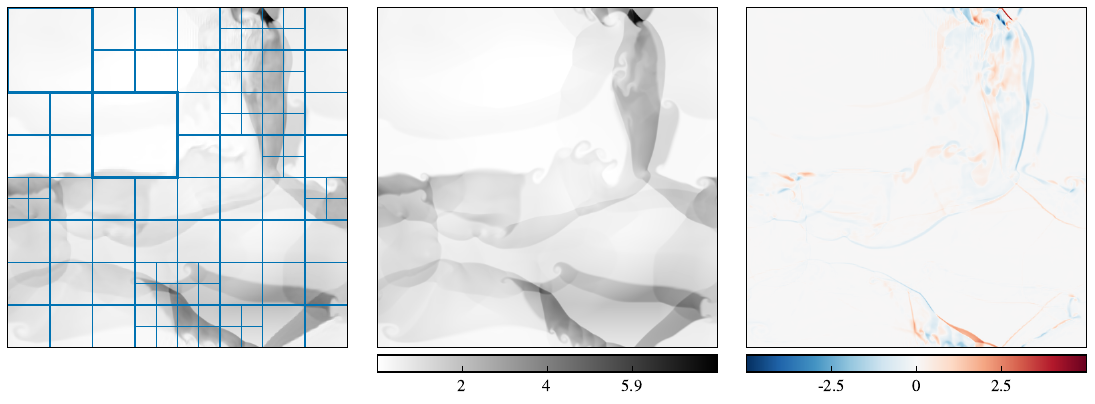}\\[2pt]
\includegraphics[width=0.88\textwidth]{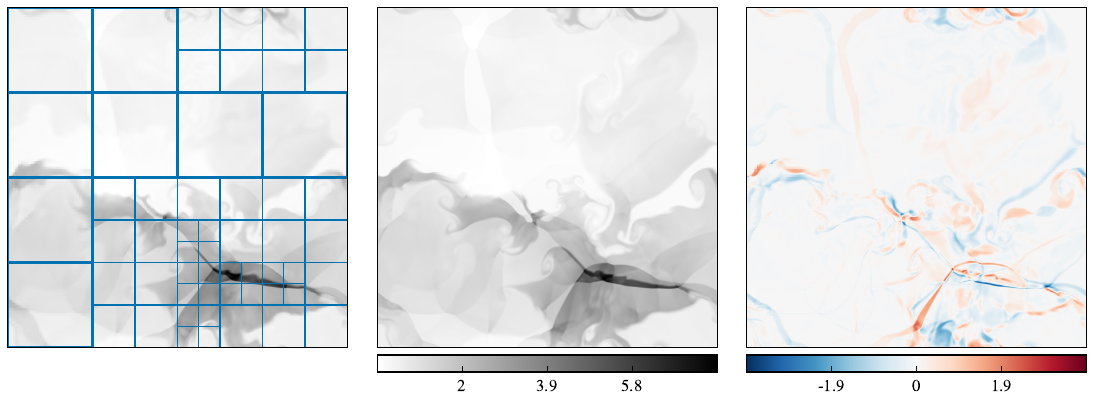}
\caption{\textbf{Adaptive rollout, frames 1 to 20.} The scale-normalized U-Net on test trajectory 17 from the truth at frame 0, at frames 1, 5, 10
and 20, top to bottom. Left the predicted density with the layout of
that step, thick lines for coarse patches and thin for fine, middle
the truth, right their difference. The rollout is at threshold 1. Each row has its own color range.}
\label{fig:adaptive_0_20}
\end{figure}

\begin{figure}[H]
\centering
\includegraphics[width=0.88\textwidth]{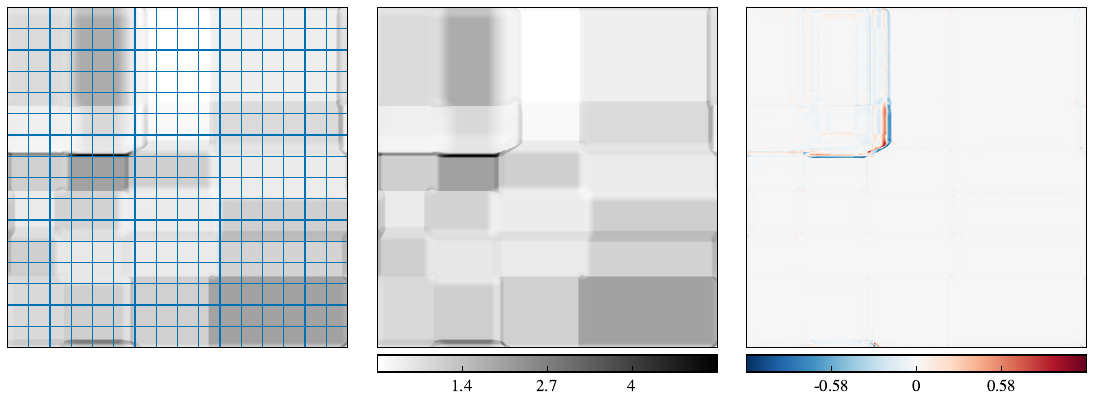}\\[2pt]
\includegraphics[width=0.88\textwidth]{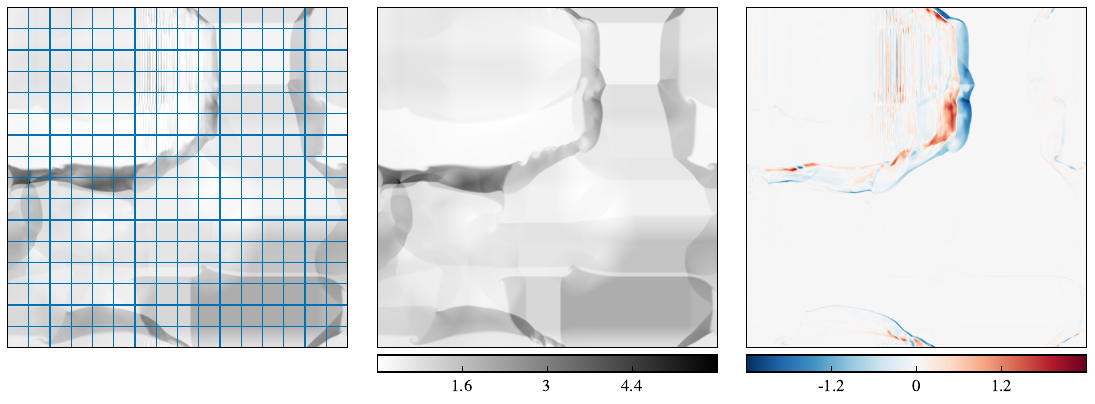}\\[2pt]
\includegraphics[width=0.88\textwidth]{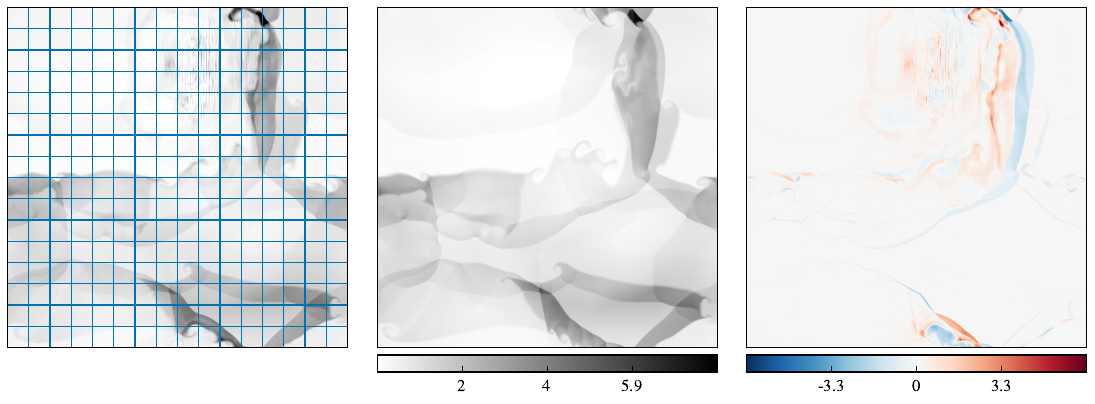}\\[2pt]
\includegraphics[width=0.88\textwidth]{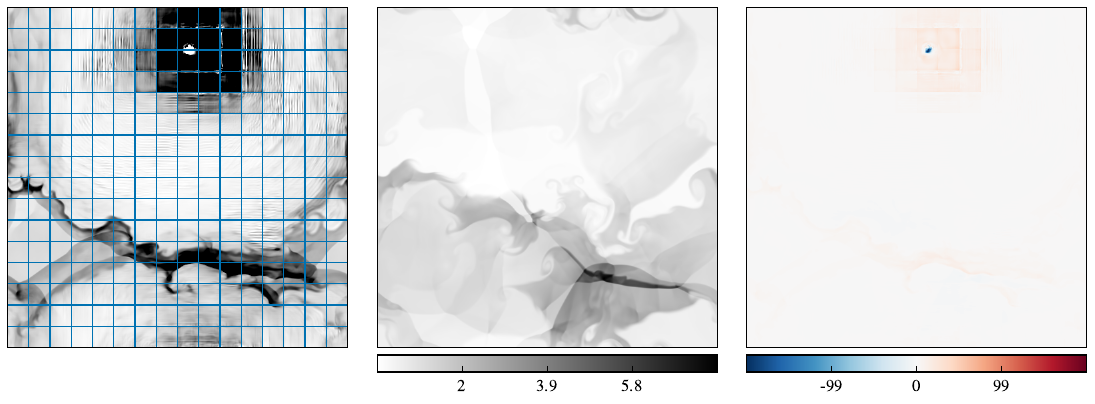}
\caption{\textbf{The scale-normalized U-Net's uniform rollout diverging.} Test
trajectory 17 from the truth at frame 0, the density at frames 1, 5,
10 and 20, top to bottom, on the uniform grid. Left the prediction,
middle the truth, right their difference, each row on its own color
range. One-cell stripes appear in the smooth low-density region behind
the leading front by frame 5 and grow into the divergence of
Table~\ref{tab:adaptive}.}
\label{fig:scale_divergence}
\end{figure}

\subsubsection{Temporal adaptive rollout}
\label{app:temporal_adaptive}

The uniform rollout of the scale-normalized U-Net no longer diverges on test trajectory 17 when the time step is halved (Table~\ref{tab:temporal_adaptive}). This trajectory has the fastest signals of the test set, up to 55.5 cells a step at $\Delta t$ (Section~\ref{sec:adaptive}). At $\Delta t / 2$ they cross at most 27.8 cells a step, still above the halo of 16, and the VRMSE at frame 20 is 0.523 against the test set median of 0.144.

\begin{table}[H]
\centering
\caption{\textbf{Temporal adaptive rollout.} Rollout VRMSE of the scale-normalized U-Net from the ground truth at frame 0, on the uniform layout. The first two columns give the mean and median over the 50 test trajectories at the time step $\Delta t$ between stored frames. The last two give test trajectory 17, on which the rollout of Table~\ref{tab:adaptive} diverges, at $\Delta t$ and at $\Delta t / 2$.}
\label{tab:temporal_adaptive}
\begin{tabular}{rrrrr}
\toprule
 & \multicolumn{2}{c}{Test split at $\Delta t$} & \multicolumn{2}{c}{Trajectory 17} \\
\cmidrule(lr){2-3}\cmidrule(lr){4-5}
Frame & mean & median & $\Delta t$ & $\Delta t / 2$ \\
\midrule
1  & 0.030 & 0.023 & 0.137 & 0.069 \\
5  & 0.153 & 0.034 & 5.356 & 0.208 \\
10 & 0.505 & 0.056 & 21.21 & 0.426 \\
15 & 0.318 & 0.096 & 9.671 & 0.487 \\
20 & 27.47 & 0.144 & 1364  & 0.523 \\
\bottomrule
\end{tabular}
\end{table}

\subsubsection{Training procedure and seed}
\label{app:seeds}
\begin{table}[H]
\centering
\caption{\textbf{PARA has the lower error under either training procedure.} One-step VRMSE on the test split at the finest level of the same four-scale U-Net at 17.5\,M parameters, trained for forty epochs under each training procedure of Table~\ref{tab:recipe}. Down a column the training procedure is shared, and PARA lowers the error by a factor of 1.5 under the whole-frame procedure and 2.7 under its own. Along a row the form is shared, and the training procedure changes the whole-frame error by 7 percent and the PARA error by a factor of 2.0.}
\label{tab:recipe_control}
\small
\begin{tabular}{lrr}
\toprule
Form & Whole-frame procedure & PARA procedure \\
\midrule
Whole frame & 0.0366 & 0.0342 \\
PARA        & \cellcolor{best}\textbf{0.0248} & \cellcolor{best}\textbf{0.0126} \\
\bottomrule
\end{tabular}
\end{table}

\begin{table}[H]
\centering
\caption{\textbf{Seed variation.} One-step and rollout VRMSE of the whole-frame U-Net and the scale-normalized PARA U-Net, each trained with two seeds, on the uniform grid. Seed 1 is the run reported in the main text. The last column is seed 1 minus seed 2 as a percentage of seed 1, negative where seed 2 has the higher error. The large difference of the scale-normalized U-Net over frames 1 to 20 comes from the divergence of its uniform rollout on trajectory 17 (Table~\ref{tab:adaptive}).}
\label{tab:seeds}
\small
\begin{tabular}{lrrr}
\toprule
& Seed 1 & Seed 2 & Difference (\%) \\
\midrule
\multicolumn{4}{l}{\emph{Whole-frame U-Net}} \\
One step      & 0.0366 & 0.0352 & 3.83 \\
Frames 1--20  & 0.6514 & 0.6267 & 3.79 \\
Frames 21--60 & 0.7606 & 0.8837 & $-16.18$ \\
\midrule
\multicolumn{4}{l}{\emph{PARA U-Net, scale normalization}} \\
One step      & 0.0120 & 0.0120 & $-0.11$ \\
Frames 1--20  & 3.4748 & 0.7100 & 79.57 \\
Frames 21--60 & 0.1706 & 0.1815 & $-6.39$ \\
\bottomrule
\end{tabular}
\end{table}

\subsubsection{Inference cost}
\label{app:inference}
\begin{figure}[H]
\centering
\includegraphics[width=0.8\linewidth]{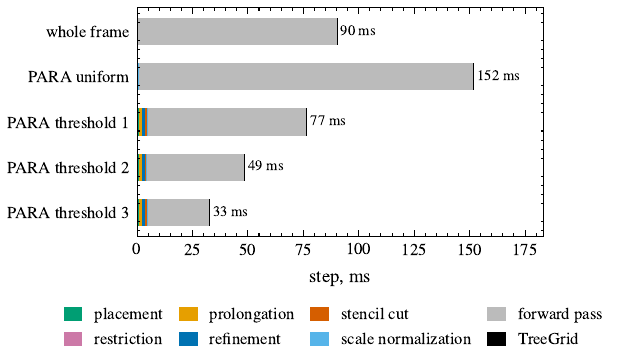}
\caption{\textbf{Wall clock of one time step by operation.} Mean over frames 21 to 60 of the 50 test trajectories with the first five steps of the run dropped as warm-up, 1995 steps, on one RTX 4090. Each bar is stacked by operation in execution order from one TreeGrid to the next. Placement, restriction and prolongation build the MultiGrid from the TreeGrid. Thresholds 1, 2 and 3 advance 130, 86 and 59 stencils per step on average against 256 on the uniform grid. Inference ran at bfloat16 for PARA, on torch 2.6.0 with CUDA 12.4, and at float16 for the whole frame, on torch 2.7.1 with CUDA 12.6. No network was compiled for this measurement.}
\label{fig:step_cost}
\end{figure}

We measure the cost of one time step of the whole-frame U-Net and of the scale-normalized PARA U-Net on the uniform grid and at thresholds 1, 2 and 3 of Table~\ref{tab:adaptive}. At all three thresholds a time step takes less wall clock than the whole frame's, 77, 49 and 33\,ms against 90\,ms, while the uniform PARA step is 1.7 times slower at 152\,ms (Figure~\ref{fig:step_cost}). Every stencil has one shape, so a step is one regular batch at every setting, and only the size of that batch changes with the layout.

The step is dominated by the forward pass, the U-Net evaluated on the batch of stencils, which scales with the stencil count at 0.5 to 0.6\,ms per stencil. The other operations, the MultiGrid construction, the refinement that computes the indicator and the layout, the stencil cut, the scale normalization and the TreeGrid assembly, are a fixed cost of about 5\,ms per step. The uniform step pays 1.4\,ms, since with every patch at the finest level it skips the refinement and the prolongation. The refinement thresholds therefore set the stencil count and with it the inference time.

Table~\ref{tab:step_cost} gives the FLOPs, the GPU utilization and the peak memory of a step. The forward pass costs 11.9\,GFLOPs per stencil in every step, so its FLOPs are proportional to the stencil count. The uniform PARA step does four times the whole frame's FLOPs, the cells of the halos, in 1.7 times its wall clock. The GPU utilization falls with the stencil count because the idle time stays at about 9\,ms per step at all three thresholds. PARA's peak memory is above the whole frame's in every row. The forward pass holds the activations of the whole stencil batch, and with the halos the uniform batch has four times the frame's cells. The peak falls with the stencil count and stays above the whole frame's, the price of the halos.

\begin{table}[H]
\centering
\caption{\textbf{FLOPs, GPU utilization and peak memory of one time step}, for the runs of Figure~\ref{fig:step_cost}. The forward pass FLOPs are counted with torch's FlopCounterMode, which covers the convolutions and matrix products, and are 11.93\,GFLOPs per stencil in every step, given here at the mean stencil count. GPU utilization is the fraction of the step's wall clock with a kernel running, from a profiler trace of the first 20 steps of test trajectory 0. Peak memory is the largest GPU memory allocated at any moment over the timed steps.}
\label{tab:step_cost}
\small
\begin{tabular}{lrrrrr}
\toprule
Configuration & Stencils & Step (ms) & GFLOPs & Utilization & Memory (GB) \\
\midrule
Whole frame      & --  & 90  & 764  & 0.99 & 0.83 \\
PARA uniform     & 256 & 152 & 3054 & 0.98 & 3.03 \\
PARA threshold 1 & 130 & 77  & 1546 & 0.88 & 2.72 \\
PARA threshold 2 & 86  & 49  & 1031 & 0.82 & 2.09 \\
PARA threshold 3 & 59  & 33  & 705  & 0.74 & 1.52 \\
\bottomrule
\end{tabular}
\end{table}

\begin{figure}[H]
\centering
\includegraphics[width=0.8\linewidth]{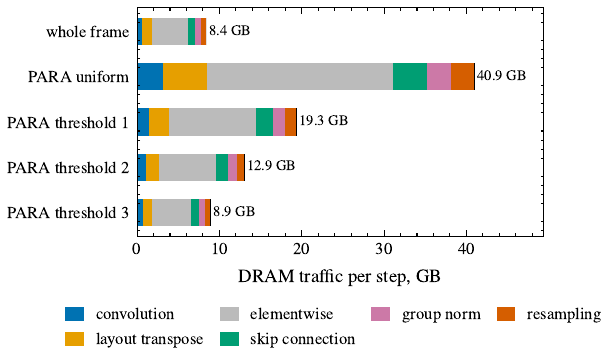}
\caption{\textbf{Memory traffic of one time step by kind of GPU kernel}, the bytes read plus the bytes written between the card's memory and its L2 cache, for the configurations of Figure~\ref{fig:step_cost}. Nsight Compute counted the bytes of every kernel over 20 steps of test trajectory 0, frames 26 to 45, after five warm-up steps. Convolution is the convolution and matrix product kernels. Layout transpose is cuDNN's transposes between channel-first and channel-last around the convolutions. Elementwise is the kernels that touch every element once, such as copies, casts, activation functions and additions. Skip connection is the U-Net's skip concatenations. Group norm is the group normalization statistics. Resampling is the pooling and the bilinear upsampling. Kernels outside these classes move less than 0.1\,GB per step and are in the bar without a legend entry. The kernels of the MultiGrid construction, the refinement, the stencil cut, the scale normalization and the TreeGrid assembly fall inside these classes and move under 0.2\,GB per step.}
\label{fig:step_traffic}
\end{figure}

Figure~\ref{fig:step_traffic} gives the memory traffic of a step, the bytes moved between the card's memory and its L2 cache, measured with NVIDIA Nsight Compute. PARA's own operations move under 1 percent of the bytes of the forward pass. A uniform PARA step launches 289 kernels. PARA's own operations are 100 of them, each on the 4 channels of the state, and together they move 0.15\,GB. The forward pass is the other 189, each on an activation of 96 channels or more, and together they move 40.8\,GB. At threshold 1 a PARA step moves 2.3 times the whole frame's bytes in 77\,ms against 90\,ms. That is 250\,GB/s against 93\,GB/s of traffic, and 20 against 8.5\,TFLOP/s in the forward pass, where the RTX 4090 peaks at 1008\,GB/s and at 165\,TFLOP/s in dense half precision with single precision accumulation on its tensor cores~\citep{nvidia2023ada}. Neither step is bound by memory bandwidth or by compute, and with the GPU busy 88 and 99 percent of the wall clock, not by kernel launches either, so the memory traffic does not limit the inference time.

\subsubsection{Scale symmetry test}
\label{app:scale_test}
Table~\ref{tab:scale} tests the three scalings of Appendix~\ref{app:scale}, each with a factor $a$. The density scaling sets $\nu = a$, the time scaling $\mu = 1/a$ and the length scaling $\lambda = a$, with the other two factors at one. We scale every input and target of the test split by $a = 0.1$ and $a = 10$ and compute the one-step VRMSE at level 4. The normalized fields and $\tau$ are unchanged under all three, so the scale-normalized U-Nets receive identical inputs, and one run per factor measures both the time and the length scaling for them. The statistical U-Net has no input for the time step or the cell size, so these two scalings reach it only through the scaled fields.

The VRMSE of the scale-normalized U-Nets is unchanged to four digits under all three scalings (Table~\ref{tab:scale}). The largest change, at $a = 0.1$ under the time scaling, comes from the metric and not from the network. The VRMSE of the Well adds $10^{-7}$ to the variance of the target, which is no longer negligible once the energy and the pressure shrink by a factor of 100.

Table~\ref{tab:scale_levels} gives the error at every level at the original scale.

\begin{table}[H]
\centering
\caption{\textbf{Normalization by level.} One-step VRMSE of the PARA U-Nets of Table~\ref{tab:scale} at $a = 1$ by the level every patch is advanced at, coarser levels prolonged to the $512^2$ grid before scoring.}
\label{tab:scale_levels}
\small
\begin{tabular}{lrrrr}
\toprule
Normalization & Level 4 & Level 3 & Level 2 & Level 1 \\
\midrule
Statistical, level channels & 0.0126 & 0.0347 & 0.0811 & 0.1515 \\
Scale, data-free, $\tau$    & 0.0120 & 0.0337 & 0.0795 & 0.1503 \\
Scale, data-derived, $\tau$ & \cellcolor{best}\textbf{0.0116} & \cellcolor{best}\textbf{0.0334} & \cellcolor{best}\textbf{0.0793} & \cellcolor{best}\textbf{0.1500} \\
\bottomrule
\end{tabular}
\end{table}

\subsection{Extension to other hyperbolic PDEs}
\label{app:extensions}
Scale normalization is dimensional analysis with the stencil's own reference quantities, so it naturally applies to other hyperbolic conservation laws that admit a scaling symmetry. For a system without a scaling symmetry, its dimensional constants give further dimensionless numbers per stencil, supplied as additional conditioning channels. We give the reference quantities for three examples, the Burgers equation, the shallow water equations and ideal MHD, to show how PARA's scale normalization extends to other PDEs. In each case the conditioning is $\tau = U \Delta t / L_s$, with $U$ the reference speed of the system, $\Delta t$ the time step and $L_s$ the stencil side length, the fraction of the stencil crossed in one step at the reference speed.

\paragraph{Burgers equation.}
The equation is
\[
\partial_t u + \partial_x \left(\frac{u^2}{2}\right) + \partial_y \left(\frac{u^2}{2}\right) = 0.
\]
The conserved field is the velocity $u$. The equation admits independent dilations of length and time. The reference quantity of a stencil is the root mean square speed $U_{\mathrm{rms}}$, since the stencil mean of $u$ can vanish, and its normalized field follows,
\[
U_{\mathrm{rms}} = \sqrt{\overline{u^2}}, \qquad
\widehat{u} = \frac{u}{U_{\mathrm{rms}}}, \qquad
\tau = \frac{U_{\mathrm{rms}}\,\Delta t}{L_s}.
\]
$U_{\mathrm{rms}}$ vanishes where $u$ is zero over the whole stencil, a case the normalization does not cover.

\paragraph{Shallow water equations.}
The equations are
\[
\partial_t h + \nabla \cdot (h \mathbf{u}) = 0, \qquad
\partial_t (h \mathbf{u}) + \nabla \cdot \left(h \mathbf{u} \otimes \mathbf{u} + \tfrac{1}{2} g h^2 \mathbf{I}\right) = 0.
\]
The conserved fields are the water height $h$ and the discharge $h \mathbf{u}$, the height times the velocity, with $g$ the gravitational acceleration. The equations admit independent dilations of length and time. The reference quantities of a stencil are its mean height $\bar{h}$ and the gravity wave speed $U_g$ at that height, and its normalized fields follow,
\[
U_g = \sqrt{g \bar{h}}, \qquad
\widehat{h} = \frac{h}{\bar{h}}, \qquad
\widehat{h\mathbf{u}} = \frac{h\mathbf{u}}{\bar{h}\,U_g}, \qquad
\tau = \frac{U_g\,\Delta t}{L_s}.
\]
The gravitational acceleration $g$ is a dimensional constant, but it drops out of the equations written in the normalized fields, so it is absorbed into the reference speed and adds no conditioning. $\bar{h}$ vanishes where the height is zero over the whole stencil, a case the normalization does not cover.

\paragraph{Ideal MHD.}
The equations are
\begin{gather*}
\partial_t \rho + \nabla \cdot (\rho \mathbf{u}) = 0, \qquad
\partial_t (\rho \mathbf{u}) + \nabla \cdot \left(\rho \mathbf{u} \otimes \mathbf{u} + \left(p + \tfrac{1}{2}|\mathbf{B}|^2\right) \mathbf{I} - \mathbf{B} \otimes \mathbf{B}\right) = 0, \\
\partial_t E + \nabla \cdot \left(\left(E + p + \tfrac{1}{2}|\mathbf{B}|^2\right) \mathbf{u} - (\mathbf{u} \cdot \mathbf{B})\,\mathbf{B}\right) = 0, \qquad
\partial_t \mathbf{B} - \nabla \times (\mathbf{u} \times \mathbf{B}) = 0.
\end{gather*}
The conserved fields are the density $\rho$, the momentum $\mathbf{m} = \rho \mathbf{u}$, the total energy density $E$ and the magnetic field $\mathbf{B}$, with $E = \tfrac{1}{2} \rho |\mathbf{u}|^2 + \varepsilon + \tfrac{1}{2} |\mathbf{B}|^2$, $\varepsilon$ the internal energy density and $p = (\gamma - 1)\,\varepsilon$ the pressure. The equations admit independent dilations of length, time and density, as the Euler equations do. The reference quantities of a stencil are its mean density $\bar{\rho}$ and the energy speed $U_E$, as in Appendix~\ref{app:scale}, and its normalized fields follow,
\[
U_E = \sqrt{\frac{\bar{E}}{\bar{\rho}}}, \qquad
\widehat{\rho} = \frac{\rho}{\bar{\rho}}, \qquad
\widehat{\mathbf{m}} = \frac{\mathbf{m}}{\bar{\rho}\,U_E}, \qquad
\widehat{E} = \frac{E}{\bar{\rho}\,U_E^2}, \qquad
\widehat{\mathbf{B}} = \frac{\mathbf{B}}{\sqrt{\bar{\rho}}\,U_E}, \qquad
\tau = \frac{U_E\,\Delta t}{L_s},
\]
the magnetic field normalized by $\sqrt{\bar{\rho}}\,U_E$ since $|\mathbf{B}|^2 / 2$ is an energy density.

\paragraph{Refinement indicator.}
The indicator of the adaptive rollout (Section~\ref{sec:adaptive}) uses the scalar $\rho p$, which is specific to the Euler equations. The indicator takes no part in training, so for another PDE the user can choose any scalar suited to it.

\subsection{Generalization to the Kelvin-Helmholtz instability}
\label{app:kh}

The flow is the Kelvin-Helmholtz setup of \cite{andres2021kh}, mapped to the periodic unit square. 
With $\xi = 2x_1 - 1$ and $\eta = 2x_2 - 1$, the primitive variables at $t = 0$ are
\begin{align}
B &= \tanh(15\,\xi + 7.5) - \tanh(15\,\xi - 7.5), \\
\rho &= \tfrac{1}{2} + \tfrac{3}{4} B, \qquad
v_1 = 0.1 \sin(2\pi\eta), \qquad
v_2 = \tfrac{1}{2}(B - 1), \qquad
p = 1,
\end{align}
with $\gamma = 1.4$. Two shear layers sit at $x_1 = 0.25$ and $x_1 = 0.75$. Across each, the density goes from 0.5 to 2 and the tangential velocity $v_2$ from $-0.5$ to $0.5$. The sinusoidal $v_1$ seeds the roll-up.

We solve the compressible Euler equations with Trixi.jl, using a discontinuous Galerkin spectral element method of polynomial degree 3 on a uniform mesh of $128^2$ elements, 512 nodes per axis. The surface flux is HLLC~\citep{toro1994hllc} and the volume flux is that of \citet{ranocha2020flux}, with the shock capturing of \citet{hennemann2021shock} on the product of density and pressure ($\alpha_{\max} = 0.5$, $\alpha_{\min} = 0.001$). Time integration is SSPRK54~\citep{spiteri2002ssprk54} at a CFL number of 0.95. The solver takes 3384 steps to reach $t = 1.5$ and saves a frame every 0.015, the frame interval of the training data, which gives 101 frames with the initial one.

To compare on the model grid, each element is split into $4 \times 4$ cells, and the solution polynomial is averaged over each cell exactly, which gives $512^2$ cell means per frame in the conservative variables. The first frame agrees with the cell means of the analytic initial condition to within an absolute difference of $6 \times 10^{-6}$ in every variable.

Both models start from the first frame and roll out autoregressively for 100 steps, with no retraining or fine-tuning. The whole-frame model runs at float16 and the data-free scale-normalized PARA at bfloat16, the precisions they were trained at. Each step is scored with the VRMSE of the Well against the DGSEM frame at the same time, averaged over density, the two momenta, energy and pressure. Persistence scores the first frame against every later frame. The test is a single trajectory.

To estimate the error of the reference itself, we repeat the simulation one refinement level finer, $256^2$ elements, project it to the same $512^2$ cells, and score it against the reference in the same way (Table~\ref{tab:kh_floor}). The two solutions differ by a VRMSE below $10^{-4}$ up to step 40 and by 0.050 at step 100, at most 9\% of the error of any PARA configuration at the same step. The difference grows quickly after step 40, where the flow starts to depend on resolution, so we do not extend the test beyond 100 steps.

\begin{table}[H]
\centering
\caption{VRMSE between the DGSEM solutions on $256^2$ and $128^2$ elements, both as $512^2$ cell means.}
\label{tab:kh_floor}
\small
\begin{tabular}{lrrrrrr}
\toprule
Step &  20 & 40 & 60 & 80 & 100 \\
\midrule
VRMSE &  $1.1 \times 10^{-5}$ & $9.0 \times 10^{-5}$ & $6.4 \times 10^{-3}$ & $2.0 \times 10^{-2}$ & $5.0 \times 10^{-2}$ \\
\bottomrule
\end{tabular}
\end{table}

\begin{figure}[H]
\centering
\includegraphics[width=0.88\linewidth]{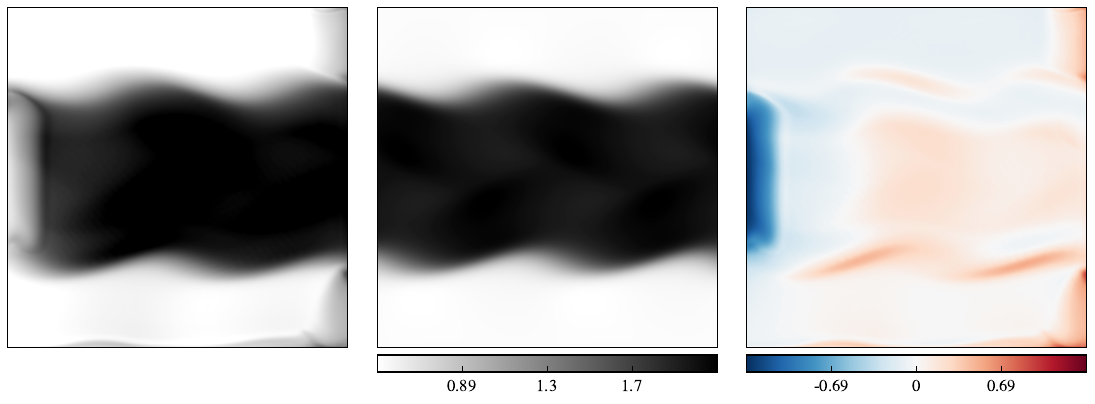}\\[2pt]
\includegraphics[width=0.88\linewidth]{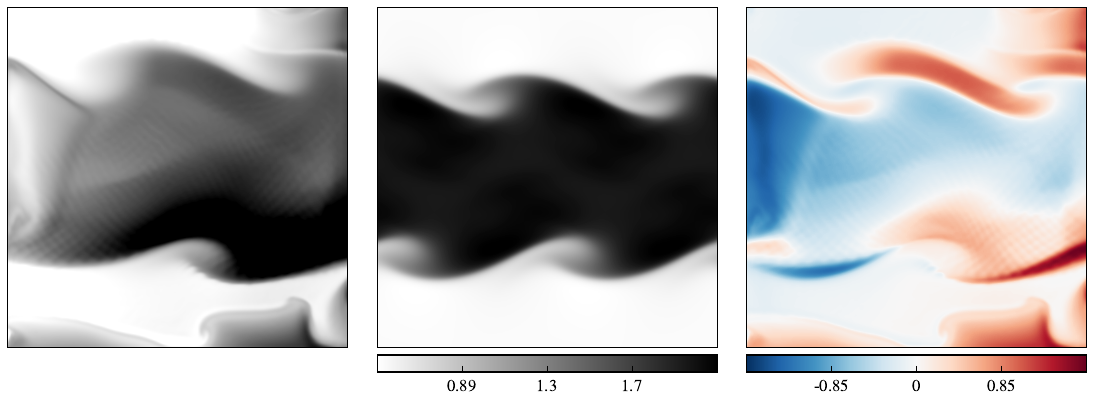}\\[2pt]
\includegraphics[width=0.88\linewidth]{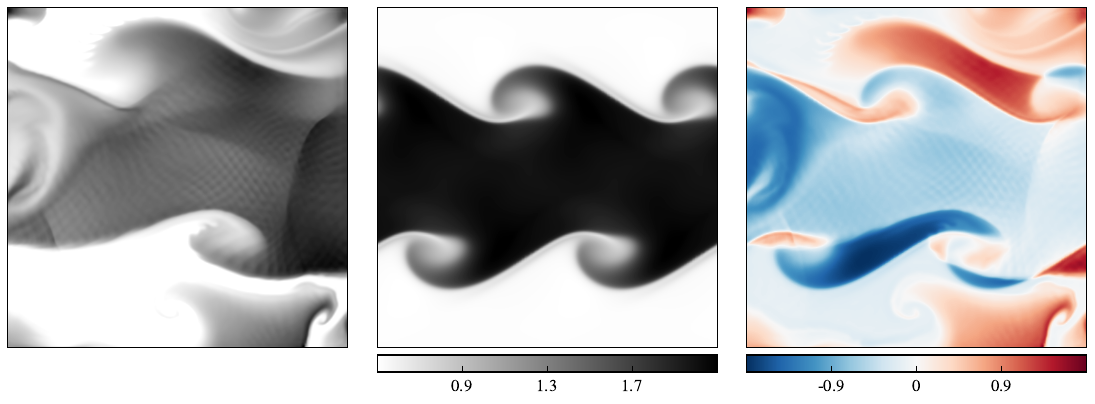}\\[2pt]
\includegraphics[width=0.88\linewidth]{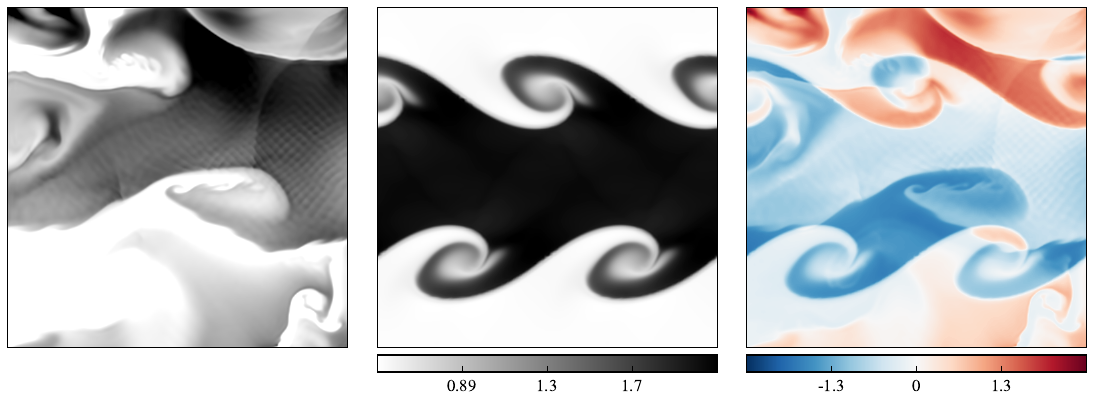}
\caption{\textbf{Kelvin-Helmholtz rollout of the whole-frame U-Net.} Density at steps 20, 40, 60 and 80, top to bottom, of the rollout of Table~\ref{tab:kh}. Left, the prediction. Middle, the reference. Right, their difference, on a color scale of its own in each row. Step 100 is in Figure~\ref{fig:kh}.}
\label{fig:kh_frame}
\end{figure}

\begin{figure}[H]
\centering
\includegraphics[width=0.88\linewidth]{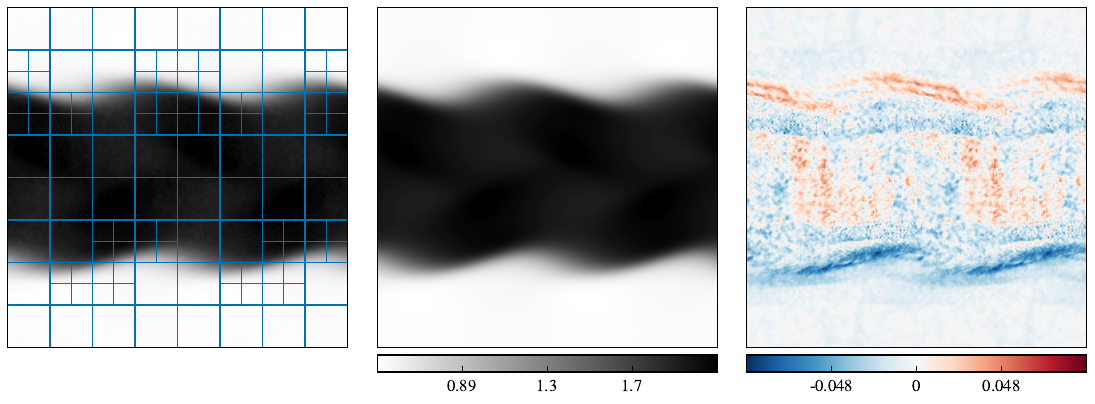}\\[2pt]
\includegraphics[width=0.88\linewidth]{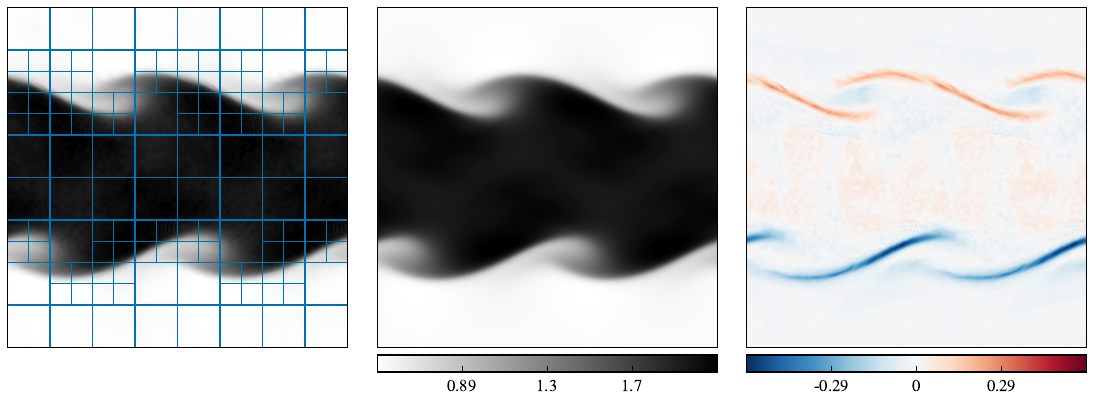}\\[2pt]
\includegraphics[width=0.88\linewidth]{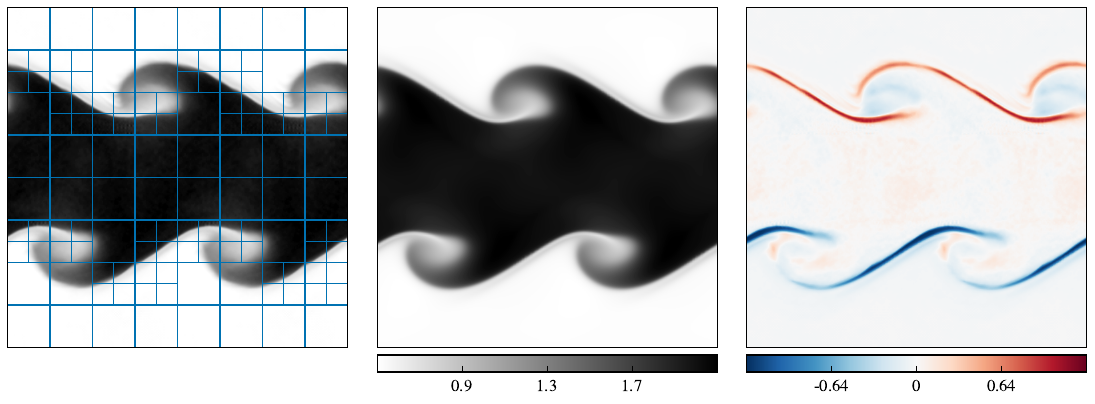}\\[2pt]
\includegraphics[width=0.88\linewidth]{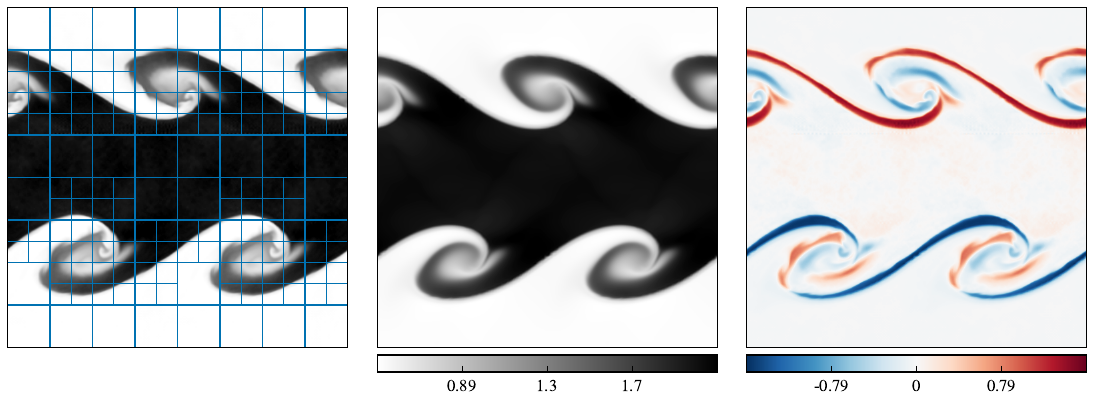}
\caption{\textbf{Kelvin-Helmholtz rollout of the scale-normalized PARA U-Net.} Density at steps 20, 40, 60 and 80, top to bottom, of the adaptive rollout of Table~\ref{tab:kh} at threshold 3. Left, the prediction with its layout. Middle, the reference. Right, their difference, on a color scale of its own in each row. Step 100 is in Figure~\ref{fig:kh}.}
\label{fig:kh_para}
\end{figure}

Table~\ref{tab:kh} gives the errors and costs of all configurations. The whole-frame model is worse than persistence at every step shown. Every PARA configuration is below persistence at every step shown. Figures~\ref{fig:kh_frame} and~\ref{fig:kh_para} show the density at steps 20 to 80 for the two configurations of Figure~\ref{fig:kh}.

The neural step times and memory are measured on one RTX 4090 as in Figure~\ref{fig:step_cost}, the mean wall clock of a whole step after 5 warm-up steps and the largest GPU memory of any step. 
The adaptive layouts use more stencils here than on the training flows, 134 per step on average at threshold 3, because the roll-up fills a growing part of the domain with fine structure. The DGSEM simulation took 93.2\,s on 24 threads of a 16-core AMD Ryzen Threadripper PRO 5955WX, 932\,ms per saved frame, with a peak resident memory of 1.66\,GB. The classical and neural costs are therefore measured on different hardware and are not a like-for-like comparison.

\begin{table}[H]
\centering
\caption{\textbf{Kelvin-Helmholtz rollout.} VRMSE against the DGSEM reference on $128^2$ elements at the given step of a rollout from frame 0, 100 steps of 0.015, averaged over the five fields, and its mean over steps 1 to 100. Persistence holds frame 0. PARA is the scale-normalized U-Net, on the uniform grid and at thresholds 1, 2 and 3 of Table~\ref{tab:adaptive}. Step is the mean wall clock of a time step on one RTX 4090, measured as in Appendix~\ref{app:inference}, with PARA at bfloat16 and the whole frame at float16. Memory is the largest GPU memory allocated at any moment over the timed steps. GFLOPs are those of the forward pass in a step, for the whole frame one forward pass on a $512^2$ frame. The reference took Trixi 932\,ms per frame on 24 CPU threads, 93.2\,s over the 100 frames, with a peak resident set of 1.66\,GB. The DGSEM solution on $256^2$ elements differs from it by a VRMSE of 0.050 at step 100 (Table~\ref{tab:kh_floor}). Figure~\ref{fig:kh} shows the density at step 100.}
\label{tab:kh}
\small
\setlength{\tabcolsep}{3pt}
\begin{tabular}{lrrrrrrrrr}
\toprule
& \multicolumn{5}{c}{VRMSE at step} & & & & \\
\cmidrule(lr){2-6}
Configuration & 20 & 40 & 60 & 80 & 100 & Mean & Step (ms) & Memory (GB) & GFLOPs \\
\midrule
Persistence      & 0.659 & 0.801 & 0.797 & 0.856 & 0.965 & 0.756 & --    & --   & --   \\
Whole frame      & 1.955 & 2.995 & 2.970 & 3.544 & 3.193 & 2.693 & 89.9  & 0.83 & 764  \\
PARA uniform     & 0.087 & 0.169 & 0.319 & 0.520 & 0.717 & 0.294 & 151.1 & 3.02 & 3054 \\
PARA threshold 1 & 0.087 & 0.168 & 0.320 & 0.516 & 0.691 & 0.290 & 120.4 & 2.49 & 2382 \\
PARA threshold 2 & 0.087 & 0.164 & 0.282 & 0.461 & 0.634 & 0.264 & 105.3 & 2.49 & 2100 \\
PARA threshold 3 & 0.094 & 0.155 & 0.253 & 0.416 & 0.553 & 0.244 & 77.7  & 2.09 & 1602 \\
\bottomrule
\end{tabular}
\end{table}

\end{document}